\documentclass[letterpaper]{article} % DO NOT CHANGE THIS
\usepackage{aaai2027}  % DO NOT CHANGE THIS
\usepackage[hyphens]{url}  % DO NOT CHANGE THIS
\usepackage{graphicx} % DO NOT CHANGE THIS
\usepackage{natbib}  % DO NOT CHANGE THIS AND DO NOT ADD ANY OPTIONS TO IT
\usepackage{caption} % DO NOT CHANGE THIS AND DO NOT ADD ANY OPTIONS TO IT
\usepackage{booktabs}

\title{RxMAS: An Evidence-Driven Multi-Agent System for Traceable Medication Recommendation}
\author{%
    Yue He\textsuperscript{\rm 1}\equalcontrib,
    Huangwei Chen\textsuperscript{\rm 2}\equalcontrib,
    Zuyi Long\textsuperscript{\rm 1},
    Tianyu Lin\textsuperscript{\rm 1},
    Yumeng Guo\textsuperscript{\rm 1},
    Feiwei Qin\textsuperscript{\rm 1}\corresponding,
    Zhu Zhu\textsuperscript{\rm 3}\corresponding
}
\affiliations{%
    \textsuperscript{\rm 1}Hangzhou Dianzi University\\
    \textsuperscript{\rm 2}Zhejiang University\\
    \textsuperscript{\rm 3}Children's Hospital, Zhejiang University School of Medicine\\
    24051101@hdu.edu.cn, huangwei\_chen@zju.edu.cn, 24151010@hdu.edu.cn, 24050804@hdu.edu.cn, 24050603@hdu.edu.cn,\\
    qinfeiwei@hdu.edu.cn, zhuzhu\_cs@zju.edu.cn
}

\usepackage{amsmath,amssymb}
\usepackage{array,tabularx}
\usepackage{tcolorbox}
\tcbuselibrary{skins,breakable}
\definecolor{PromptFrame}{HTML}{344553}
\definecolor{PromptBody}{HTML}{F8FAFB}
\definecolor{PromptTitle}{HTML}{EAF0F5}
\definecolor{PromptDivider}{HTML}{677580}
\newtcolorbox{rxprompt}[2][]{
  enhanced, breakable, width=\linewidth,
  colback=PromptBody,colframe=PromptFrame,
  colbacktitle=PromptTitle,coltitle=PromptFrame,
  title={#2},fonttitle=\bfseries\fontsize{10.8}{12.2}\selectfont,
  halign title=center,
  fontupper=\normalfont\fontsize{9.5}{11}\selectfont\raggedright\setlength{\parskip}{5.6pt},
  boxrule=0.7pt,titlerule=0.6pt,arc=2.8mm,
  boxsep=0pt,left=5.5pt,right=5.5pt,top=2.8pt,bottom=2.8pt,
  toptitle=5pt,bottomtitle=5pt,
  before skip=6pt,after skip=6pt,#1
}

\newcommand{\field}[1]{{%
  \let\fieldunderscore\_%
  \def\_{\fieldunderscore\allowbreak}%
  #1%
}}
\newcommand{\tablenote}[1]{%
  \par\smallskip{\raggedright\footnotesize #1\par}%
}
\newcolumntype{Y}{>{\raggedright\arraybackslash}X}
\begin{document}

\maketitle

\begin{abstract}
Medication recommendation is an important task in clinical decision support, aiming to identify a safe medication set for the target visit. Existing methods have improved predictive performance and medical reasoning. However, most methods still provide limited traceable evidence for specific medication choices and make little distinction among different medication needs. To address these limitations, we propose RxMAS, an evidence-driven multi-agent system for traceable medication recommendation. RxMAS treats the complete medication set as the decision unit in a hierarchical candidate space that distinguishes the continuation of current medications from the selection of additional medications. A dual-source evidence mechanism integrates empirical prescribing evidence with medical knowledge evidence. The resulting evidence is used to assess candidate medication combinations in terms of therapeutic goal coverage, support from prescribing priors, and patient-specific safety risks. The system links medication inclusion or exclusion decisions to supporting evidence, establishing a traceable evidence trail for an auditable recommendation report. Experiments on MIMIC-III and MIMIC-IV show that RxMAS improves medication recommendation performance and effectively controls drug-drug interaction risk.
\end{abstract}

\section{Introduction}

Medication recommendation is an important research direction in clinical decision support. It aims to identify a safe medication set tailored to the patient's current visit from electronic health records. Unlike general recommendation tasks, medication recommendation directly concerns safe medication use in clinical practice. Models must therefore consider the patient's longitudinal clinical context to recognize changes in clinical condition and infer the corresponding therapeutic needs. Clinical treatment often involves multiple medications. The suitability of an individual medication does not guarantee the soundness of the complete combination. Accordingly, the task extends beyond identifying the medications needed at the target visit. It should provide verifiable medical evidence for specific medication choices while assessing the potential risks of the complete medication set under the patient's current condition.

\begin{figure}[!t]
    \centering
    \includegraphics[width=\columnwidth]{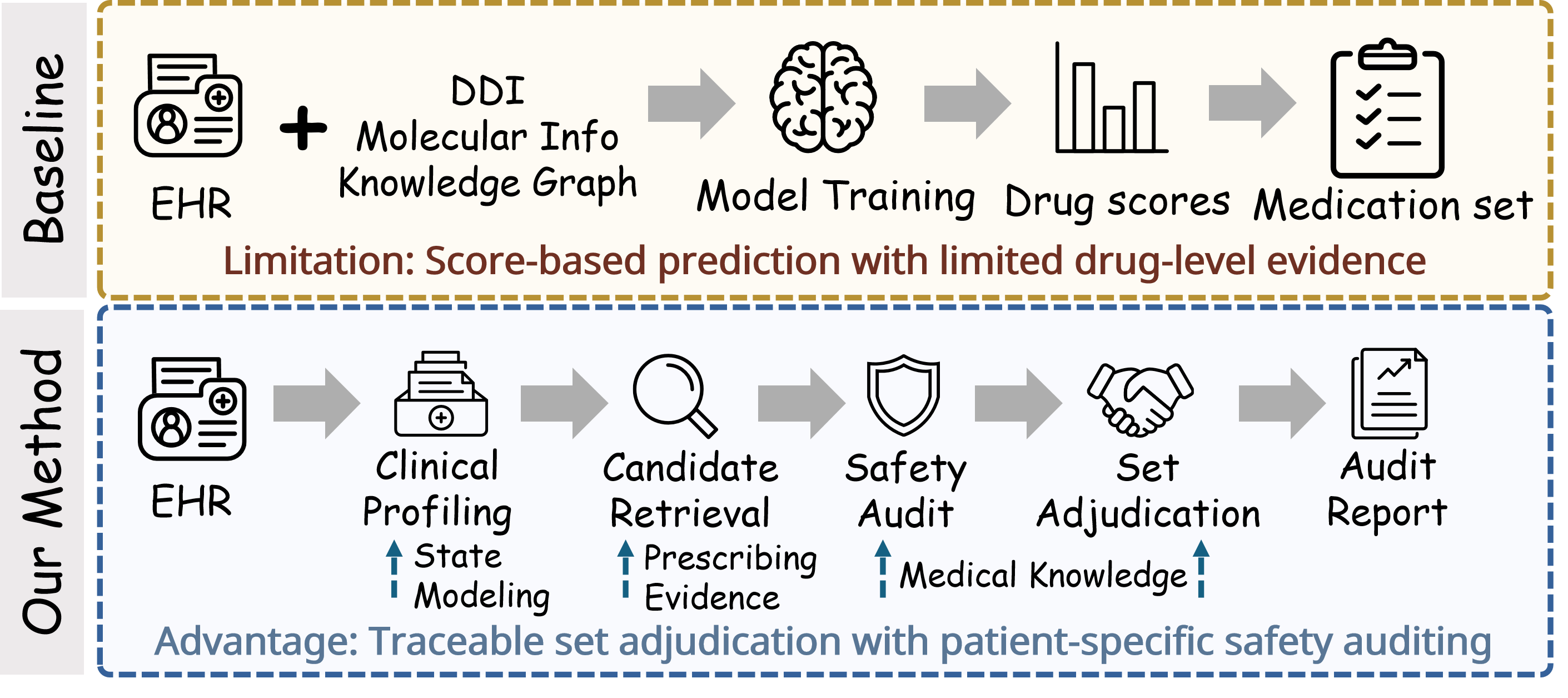}
    \caption{Comparison between the conventional medication recommendation paradigm and RxMAS.}
    \label{fig:comparison}
\end{figure}

Existing medication recommendation methods primarily rely on longitudinal electronic health records to model changes in clinical status and the corresponding medication needs \citep{shang2019gamenet,yang2021amicron,kim2025hidr}. Historical information improves medication prediction performance, allowing models to better characterize disease progression. However, the basis for these decisions is typically represented by prediction scores or latent representations that cannot be readily converted into directly verifiable medical evidence. When a recommendation requires further review, these internal representations are difficult to map to explicit prescribing rationales. As shown in Figure~\ref{fig:comparison}, existing methods can identify potential medications but offer limited supporting evidence for specific medication choices.

The incorporation of medical knowledge has expanded the safety basis of medication recommendation, enabling better identification of potential medication risks \citep{yang2021bsafedrug,chen2023carmen,bhoi2023refine}. However, existing safety mechanisms still focus primarily on drug-drug interactions or specific contraindications. Patient-specific factors, such as organ function and abnormal laboratory results, remain insufficiently integrated. Consequently, risk assessment often remains at a general safety level. Such assessment cannot adequately capture how the same medication combination may pose different risks across patients. It also offers limited support for a joint review of the complete medication set that accounts for patient-specific risks.

Recent advances in large language models and agent-based techniques have enabled structured reasoning across diverse domains \citep{jia2026scimind,shi2026realm}. In healthcare, these advances support complex clinical reasoning \citep{zhu2026pathlens} and medication recommendation \citep{fan2025flame,xu2025kellm}. However, many methods based on large language models still process different medication needs within a single context. They lack a hierarchical candidate space that explicitly separates the continuation of current medications from the selection of additional medications. Without targeted information organization, redundant historical content may obscure current therapeutic needs. This interference can distort decisions about medication continuation or additional medication selection \citep{hager2024evaluation,asgari2025framework}. Moreover, existing methods provide limited records of evidence provenance or its role in decision-making. As a result, the evidence behind individual medication recommendations remains difficult to trace, limiting systematic review and verification of the recommendation process.

To bridge these gaps, we propose RxMAS, an evidence-driven multi-agent system for traceable medication recommendation. RxMAS constructs a hierarchical candidate space for the target visit. Within this space, current medications retained after review form a fixed continuation medication set, while additional candidates are organized around clinical subtasks. A verifiable dual-source evidence mechanism combines empirical prescribing evidence with medical knowledge evidence, providing pre\-scrib\-ing-prior support, indication support, and patient-spe\-cif\-ic safety evidence for candidate medications. The system treats the complete medication set as a unified decision unit, balancing therapeutic goal coverage against risks arising from medication combinations. A traceable evidence trail consolidates the evidence underlying each medication decision, providing the basis for an auditable recommendation report. In this way, RxMAS reframes traditional medication set prediction as evidence-supported decision-making at the medication-set level.

Our main contributions are as follows:
\begin{itemize}
    \item We propose RxMAS, an evidence-driven multi-agent system. By explicitly linking each medication decision to supporting evidence from empirical prescribing practice or medical knowledge, RxMAS improves the traceability of the recommendation process.
    \item We introduce a hierarchical candidate space that separates the continuation of current medications from the selection of additional medications, improving recommendation completeness while preserving treatment continuity.
    \item We develop a multi-objective medication-set adjudication mechanism that evaluates candidate medication combinations to improve the reliability of decisions for the patient's complete medication set.
    \item On MIMIC-III and MIMIC-IV, RxMAS achieves competitive medication recommendation performance and effectively controls the risk of drug-drug interactions.
\end{itemize}

\begin{figure*}[!t]
    \centering
    \includegraphics[width=\textwidth]{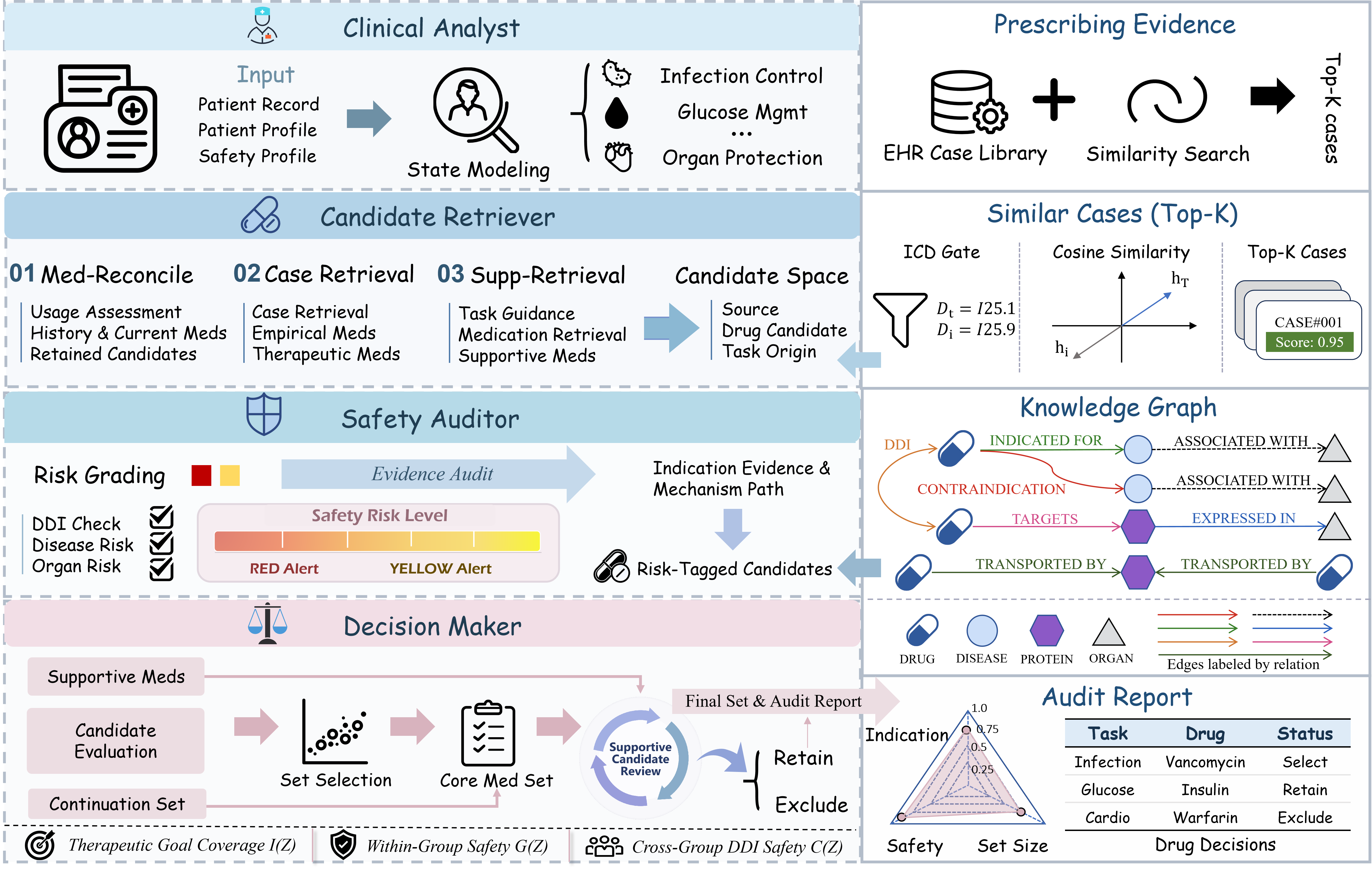}
    \caption{Overview of RxMAS. The four agents combine empirical prescribing evidence and medical knowledge to construct candidates, audit risks, select the final medication set, and generate an auditable recommendation report.}
    \label{fig:overview}
\end{figure*}

\section{Related Work}

\subsection{EHR-Based Medication Recommendation}

\hyphenation{historical information} Early studies modeled medication recommendation as multi-label learning or medication-combination generation \citep{choi2016retain,zhang2017leap}. Later methods used memory mechanisms, graph structures, or generative models to capture longitudinal changes in patient states and medication use \citep{le2018dmnc,shang2019gamenet,wu2022cognet}. Recent studies leverage patient history for medication-set prediction \citep{kim2024vita,meng2024mgrn,mi2024acdnet,kim2025hidr,zhang2025sspnet}, with further work distinguishing continued medications from newly added ones \citep{yang2021amicron,wu2025armr}. However, decisions are often represented by prediction scores or latent representations, providing limited verifiable evidence for medication choices and rarely clarifying the~role~of~historical~information.

\subsection{Knowledge-Enhanced Safe Recommendation}

Prior studies incorporated drug interactions, molecular structures, and contraindications into medication-combination prediction to improve recommendation safety \citep{shang2019gamenet,yang2021bsafedrug,chen2023carmen,yang2025sdrbt}. Further studies address patient-specific interaction risks and contraindications \citep{bhoi2023refine,xu2025kellm,qiao2026katmed}. Recent methods use knowledge paths or negative relations to support risk analysis and recommendation explanations \citep{zhang2026kehgcn}. However, external knowledge mainly informs recommendations through abstract representations or aggregate safety objectives. Its role in individual medication inclusion or exclusion remains unclear, and methods provide limited support for jointly assessing patient-specific risks across the complete medication set.

\subsection{LLM-Based Medication Recommendation}

Medical LLMs can interpret clinical text and integrate medical knowledge to jointly analyze patient records \citep{singhal2023clinicalknowledge,singhal2025expert,liu2024clinicbench}. These capabilities have been applied to medication recommendation and medical reasoning \citep{fan2025flame,xu2025kellm}. However, redundant information may obscure key clinical cues, while insufficient differentiation of therapeutic needs may limit recommendation reliability \citep{hager2024evaluation,asgari2025framework,li2026finemed}. Existing clinical agent systems mainly focus on interpreting complex clinical records and collaborative reasoning \citep{shi2024ehragent,wang2025colacare,chen2026beyond,chen2026uromas,zhan2026medcollab}, but rarely maintain unified records of the evidence underlying medication decisions. This limits the traceability of medication decisions and makes it difficult to systematically review and verify the supporting evidence.

\section{Method}

As shown in Figure~\ref{fig:overview}, RxMAS comprises four sequential agents that share structured evidence through predefined objects. Clinical Analyst builds the patient profile and identifies current therapeutic needs. Candidate Retriever uses these needs to construct a hierarchical candidate space. Safety Auditor assesses indication support and patient-specific risks. Decision Maker combines evidence from the preceding agents to assess the complete medication set and produce the final recommendation and its auditable report.

\subsection{Patient State Modeling}

Clinical Analyst constructs the patient profile from the target visit and longitudinal EHRs, capturing clinical status, therapeutic needs, and patient-specific safety information:
\begin{equation}
P_T=\{H_T,T_T,C_T^{\mathrm{ICD}},Q_T,M_T,X_T\}.
\end{equation}
Here, $H_T$ represents current clinical status and its changes over time, and $T_T$ denotes the set of clinical subtasks. $C_T^{\mathrm{ICD}}$ holds the target-visit diagnosis codes, and $Q_T$ captures patient-specific safety information. $M_T$ records current and prohibited medications. $X_T$ contains supplementary information on diagnoses, procedures, and clinical summaries documented during the patient's previous visits.

Using structured prompts, Clinical Analyst organizes the current therapeutic needs into multiple subtasks. Each subtask contains a task identifier, description, priority, relevant clinical entities, and medication-category hints. Based on therapeutic urgency and necessity, priorities are classified as critical, high, or medium. These priorities guide subsequent candidate retrieval and medication-set adjudication.

\subsection{Evidence-Supported Candidate Retrieval}

Candidate Retriever builds a hierarchical candidate space from the patient profile in three rounds of structured prompting. In each round, the large language model generates candidates under a distinct evidence context. Retrieved empirical cases are screened before rule-based output correction and drug normalization. This yields
\begin{equation}
C_T=\{M_T^{\mathrm{fixed}},G_T^{\mathrm{opt}},G_T^{\mathrm{hint}}\}.
\end{equation}
Here, $M_T^{\mathrm{fixed}}$ denotes the continuation medication set, $G_T^{\mathrm{opt}}$ contains the therapeutic candidate groups, and $G_T^{\mathrm{hint}}$ represents the supportive candidate set.

\textbf{Current Medication Reconciliation.} Using the patient's clinical status and medication history, the first round determines which current medications should be continued or removed. Prohibited-medication information and hard exclusion criteria are then applied to revise the result. A therapeutic coverage mapping is also used to recover omitted medications that require continuation. The resulting continuation medication set $M_T^{\mathrm{fixed}}$ preserves treatment continuity.

\textbf{Therapeutic Candidate Retrieval.} For each therapeutic subtask, the second round retrieves historical cases with matching diagnostic contexts from the empirical prescribing evidence base. Historical cases are first screened using three-character diagnosis-code prefixes. Patient-state similarity is then used for threshold-based filtering, and the top $K$ cases are selected. Their observed prescriptions, together with the current subtask and patient-specific safety information, form the evidence context for generating the corresponding therapeutic candidate groups $G_T^{\mathrm{opt}}$.

\textbf{Supportive Candidate Retrieval.} The third round addresses supportive subtasks such as complication prevention. Medication-category hints in the patient profile define the corresponding evidence context, allowing the large language model to generate the supportive candidate set $G_T^{\mathrm{hint}}$.

\subsection{Safety Auditing}

Safety Auditor integrates candidate medication groups, patient-specific safety information $Q_T$, and medical knowledge resources $K$ to identify potential medication risks in candidate medications and their combinations.

Each safety alert records the associated clinical task, involved medications, clinical context, mechanism path, and risk details. Based on severity, alerts are classified into two levels: RED and YELLOW. RED denotes high-severity risks, whereas YELLOW indicates warning-level risks that require cautious assessment or monitoring.

Let $r$ and $y$ denote the numbers of RED and YELLOW alerts, respectively, in the candidate group or medication combination being audited. The safety score is defined as
\begin{equation}
\begin{array}{l}
S(r,y)=\max\big(0,\,
1-0.40\min(r,2)-0.10y\\
\quad -0.20\max(0,r-2)\big).
\end{array}
\end{equation}
The score ranges from $0$ to $1$, with larger penalties for RED alerts. It is used to assess the safety of candidate medication groups and medication combinations.

Safety auditing covers both candidate groups and medication combinations. Group-level checks include within-group drug-drug interactions, drug-disease risks, and organ-specific risks. Combination-level checks assess newly introduced interactions across candidate groups and between additional candidates and the continuation medication set.

\subsection{Medication-Set Constraints and Selection}

Using the audited continuation medication set $M_T^{\mathrm{fixed}}$ as a fixed starting point, Decision Maker selects a core candidate combination $Z^\ast$ from the therapeutic candidate groups $G_T^{\mathrm{opt}}$. The selected combination is then merged with the continuation medication set to form the core medication set $M(Z^\ast)$.

Once the core medication set is established, Decision Maker sequentially screens supportive candidates for DDIs against the current set, adding each accepted candidate before evaluating the next. Only supportive medications that trigger no RED-level alerts during the joint safety audit are retained in the final recommended medication set.

\subsubsection{Candidate Evaluation}

After mapping candidate medications to ATC level 4 categories, the system defines the prescribing prior of category $a$ using diagnosis-medication associations and medication co-occurrence relations:
\begin{equation}
\pi_T(a)=\max\left\{
\begin{array}{@{}l@{}}
\displaystyle\max_{d\in C_T^{\mathrm{ICD}}}P(a\mid d),\\
\displaystyle\max_{c\in A(M_T^{\mathrm{fixed}})}P(a\mid c)
\end{array}
\right\}.
\end{equation}
Here, $A(\cdot)$ maps medications to ATC level 4 categories. The two conditional probabilities quantify prescribing associations with current diagnoses and continuation-medication categories, respectively. Candidates with prescribing priors below the predefined threshold are filtered out before entering the final medication-set selection process.

For medication $m$ and clinical subtask $t$, the indication support score combines a candidate-ranking signal with supporting evidence from the medical knowledge graph:
\begin{equation}
s_{\mathrm{ind}}(m,t)
=0.3s_{\mathrm{rank}}(m,t)+0.7s_{\mathrm{KG}}(m,t).
\end{equation}
Medications ranked first, second, and third receive $s_{\mathrm{rank}}$ scores of 1.0, 0.8, and 0.6, respectively, while those ranked fourth or lower receive 0.4. The score $s_{\mathrm{KG}}$ is determined by whether the knowledge graph contains a valid path linking the medication to the corresponding therapeutic goal.

Let $M_g$ denote the medications in candidate group $g$. For subtask $t$, the group support score is the average of the indication support scores of the medications in that group:
\begin{equation}
I(g,t)=\frac{1}{|M_g|}\sum_{m\in M_g}s_{\mathrm{ind}}(m,t).
\end{equation}
The coverage of combination $Z$ weights the strongest support for each subtask by its priority:
\begin{equation}
I(Z)=\frac{\sum_{t\in T_T^{\mathrm{opt}}} w_t \max_{g\in Z:\,t\in T_g} I(g,t)}
          {\sum_{t\in T_T^{\mathrm{opt}}} w_t}.
\end{equation}
Here, $T_g$ denotes the subtasks supported by group $g$. The therapeutic subtasks used to optimize the core medication combination form the set $T_T^{\mathrm{opt}}\subseteq T_T$. The weights $w_t$ are 3, 2, and 1 for critical, high, and medium subtasks, respectively. An uncovered subtask receives a support score of 0.

\subsubsection{Multi-Objective Medication-Set Adjudication}

The system evaluates each feasible combination $Z$ constructed from $G_T^{\mathrm{opt}}$ in terms of therapeutic goal coverage, within-group safety, and cross-group DDI safety:
\begin{equation}
F(Z)=\left(I(Z),G(Z),C(Z)\right).
\end{equation}
Both safety objectives use $S(r,y)$ with alert counts from their respective audits. The within-group objective $G(Z)$ uses alerts for drug-drug interactions, drug-disease risks, and organ-specific risks within candidate groups. The cross-group DDI objective $C(Z)$ uses alerts for newly introduced interactions across candidate groups and between candidate medications and the continuation medication set.

To explore different trade-offs between therapeutic goal coverage and safety, RxMAS applies the $\epsilon$-constraint method to identify representative candidate combinations. The thresholds are drawn from safety scores observed among feasible combinations rather than set to a single predefined value. Given $(\epsilon_g,\epsilon_c)$, the system solves:
\begin{equation}
\begin{array}{l}
\hat{Z}(\epsilon_g,\epsilon_c)=\arg\max\limits_{Z\in\Omega}I(Z),\\
\mathrm{s.t.}\quad G(Z)\geq\epsilon_g,\quad C(Z)\geq\epsilon_c.
\end{array}
\end{equation}
Here, $\Omega$ denotes the feasible candidate combination space, and $\hat{Z}(\epsilon_g,\epsilon_c)$ is the optimal combination under the given safety thresholds.

The Pareto candidate set $\mathcal{P}_T$ includes both the representative solutions obtained at different safety thresholds and the solutions that are nondominated in the space defined by the three evaluation objectives.

The system ranks the candidates in $\mathcal{P}_T$ by their weighted scores and selects the top-ranked combination:
\begin{equation}
\begin{array}{l}
Z^\ast=\arg\max\limits_{Z\in\mathcal{P}_T}
\big[\alpha_I I(Z)+\alpha_G G(Z)\\
\qquad {}+\alpha_C C(Z)-P_{\mathrm{count}}(Z)\big].
\end{array}
\end{equation}
Here, $\alpha_I$, $\alpha_G$, and $\alpha_C$ denote the weights for therapeutic goal coverage, within-group safety, and cross-group DDI safety, respectively. The size penalty $P_{\mathrm{count}}(Z)$ applies only to combinations with more than 12 medications.

\begin{table*}[!t]
\centering
\begingroup
\setlength{\tabcolsep}{1mm}
\fontsize{9}{10}\selectfont
\begin{tabular*}{\textwidth}{@{\extracolsep{\fill}}lcccccccccccc}
\toprule
 & \multicolumn{6}{c}{\textbf{MIMIC-III}} & \multicolumn{6}{c}{\textbf{MIMIC-IV}}\\
\cmidrule(lr){2-7}\cmidrule(lr){8-13}
\textbf{Method} & \textbf{Prec.} & \textbf{Rec.} & \textbf{F1} & \textbf{Jacc.} & \textbf{DDI} & \textbf{Drugs} & \textbf{Prec.} & \textbf{Rec.} & \textbf{F1} & \textbf{Jacc.} & \textbf{DDI} & \textbf{Drugs}\\
\midrule
\multicolumn{13}{l}{\emph{General LLMs}}\\
GPT-4o & 0.3783 & \underline{0.4923} & 0.4128 & 0.2708 & 0.1062 & 18.03 & 0.3339 & \textbf{0.5088} & 0.3894 & 0.2523 & 0.0926 & 18.30\\
Qwen3-Max & 0.5042 & 0.4008 & 0.4294 & 0.2856 & 0.1161 & 11.13 & 0.4477 & 0.4212 & 0.4152 & 0.2739 & 0.0969 & 11.07\\
DeepSeek-V4 & 0.4593 & 0.4688 & 0.4438 & 0.2963 & 0.1253 & 14.42 & 0.4162 & 0.4968 & 0.4347 & 0.2909 & 0.0990 & 14.53\\
\midrule
\multicolumn{13}{l}{\emph{Medical LLMs and agents}}\\
ChatDoctor & 0.4917 & 0.2820 & 0.3234 & 0.2087 & 0.1056 & 7.57 & \textbf{0.5027} & 0.2702 & 0.3196 & 0.2090 & \textbf{0.0714} & 5.98\\
ClinicalGPT & 0.1923 & 0.1669 & 0.1706 & 0.0976 & 0.1752 & 11.45 & 0.1775 & 0.1846 & 0.1730 & 0.0988 & 0.1768 & 12.16\\
RareAgents & 0.3312 & 0.2693 & 0.2813 & 0.1707 & \underline{0.0935} & 11.11 & 0.2682 & 0.2522 & 0.2473 & 0.1480 & 0.0942 & 11.36\\
\midrule
\multicolumn{13}{l}{\emph{RxMAS variants}}\\
\textbf{RxMAS (GPT-4o)} & 0.4969 & 0.4734 & \underline{0.4624} & \underline{0.3145} & 0.0955 & 13.40 & 0.4608 & \underline{0.5082} & \underline{0.4617} & \underline{0.3156} & 0.1001 & 13.54\\
\textbf{RxMAS (Qwen3-Max)} & \underline{0.5061} & 0.4643 & 0.4616 & 0.3133 & 0.0950 & 12.87 & 0.4635 & 0.4831 & 0.4523 & 0.3077 & 0.0922 & 12.62\\
\textbf{RxMAS (DeepSeek-V4)} & \textbf{0.5150} & \textbf{0.5014} & \textbf{0.4884} & \textbf{0.3354} & \textbf{0.0881} & 13.73 & \underline{0.4661} & 0.5062 & \textbf{0.4664} & \textbf{0.3201} & \underline{0.0879} & 13.11\\
\bottomrule
\end{tabular*}
\endgroup
\caption{Drug-Level Recommendation Performance on MIMIC-III and MIMIC-IV.}
\label{tab:drug_results}
\end{table*}

\begin{table*}[!t]
\centering
\begingroup
\setlength{\tabcolsep}{1mm}
\fontsize{9}{10}\selectfont
\begin{tabular*}{\textwidth}{@{\extracolsep{\fill}}lcccccccccccc}
\toprule
 & \multicolumn{6}{c}{\textbf{MIMIC-III}} & \multicolumn{6}{c}{\textbf{MIMIC-IV}}\\
\cmidrule(lr){2-7}\cmidrule(lr){8-13}
\textbf{Method} & \textbf{Prec.} & \textbf{Rec.} & \textbf{F1} & \textbf{Jacc.} & \textbf{DDI} & \textbf{Drugs} & \textbf{Prec.} & \textbf{Rec.} & \textbf{F1} & \textbf{Jacc.} & \textbf{DDI} & \textbf{Drugs}\\
\midrule
\multicolumn{13}{l}{\emph{Supervised baselines}}\\
CARMEN & 0.3636 & \textbf{0.5267} & 0.4100 & 0.2654 & 0.2862 & 19.04 & 0.2589 & 0.4212 & 0.3043 & 0.1880 & 0.2156 & 11.07\\
GAMENet & 0.4036 & 0.4140 & 0.3945 & 0.2787 & 0.1871 & 11.16 & \underline{0.5486} & 0.4530 & 0.4785 & 0.3277 & 0.1861 & 10.15\\
LEAP & 0.5106 & 0.5174 & 0.4935 & 0.3395 & 0.2225 & 14.62 & 0.4880 & 0.4344 & 0.4417 & 0.2952 & \underline{0.1665} & 11.01\\
VITA & \underline{0.5824} & 0.4825 & 0.5048 & 0.3490 & 0.2322 & 12.22 & 0.4961 & 0.4638 & 0.4547 & 0.3134 & 0.1776 & 7.48\\
\midrule
\multicolumn{13}{l}{\emph{General LLMs}}\\
GPT-4o & 0.5027 & \underline{0.5193} & 0.4926 & 0.3379 & 0.2052 & 15.39 & 0.4325 & \textbf{0.5675} & 0.4733 & 0.3223 & 0.1781 & 15.64\\
Qwen3-Max & \textbf{0.6138} & 0.4409 & 0.4942 & 0.3412 & 0.2286 & 10.04 & 0.5363 & 0.4548 & 0.4719 & 0.3233 & 0.2084 & 10.04\\
DeepSeek-V4 & 0.5590 & 0.4945 & 0.5025 & 0.3456 & 0.2348 & 13.42 & 0.4968 & \underline{0.5508} & \underline{0.5017} & \underline{0.3481} & 0.2028 & 13.36\\
\midrule
\multicolumn{13}{l}{\emph{Medical LLMs and agents}}\\
ChatDoctor & 0.5695 & 0.2996 & 0.3554 & 0.2331 & 0.1901 & 7.52 & \textbf{0.5641} & 0.2951 & 0.3528 & 0.2350 & \textbf{0.1489} & 5.91\\
ClinicalGPT & 0.2975 & 0.2033 & 0.2301 & 0.1359 & \textbf{0.1690} & 9.64 & 0.2702 & 0.2343 & 0.2394 & 0.1424 & 0.1960 & 10.17\\
RareAgents & 0.5151 & 0.3029 & 0.3642 & 0.2320 & \underline{0.1722} & 8.59 & 0.4109 & 0.3056 & 0.3341 & 0.2103 & 0.1722 & 8.86\\
\midrule
\multicolumn{13}{l}{\emph{RxMAS variants}}\\
\textbf{RxMAS (GPT-4o)} & 0.5708 & 0.5180 & 0.5167 & \underline{0.3608} & 0.1935 & 12.84 & 0.5017 & 0.5410 & 0.4972 & 0.3473 & 0.1790 & 13.29\\
\textbf{RxMAS (Qwen3-Max)} & 0.5813 & 0.5114 & \underline{0.5177} & \textbf{0.3614} & 0.1991 & 12.42 & 0.5010 & 0.5095 & 0.4826 & 0.3342 & 0.1853 & 12.38\\
\textbf{RxMAS (DeepSeek-V4)} & 0.5747 & 0.5088 & \textbf{0.5180} & 0.3597 & 0.1896 & 13.48 & 0.5121 & 0.5458 & \textbf{0.5175} & \textbf{0.3551} & 0.1753 & 12.86\\
\bottomrule
\end{tabular*}
\endgroup
\caption{ATC Level 4 Recommendation Performance on MIMIC-III and MIMIC-IV.}
\label{tab:atc4_results}
\end{table*}

\subsection{Report Generation}

For each medication entering adjudication, Decision Maker records its clinical subtask, candidate source, empirical prescribing evidence, medical knowledge evidence, safety audit result, and final decision.

These records link medication decisions to their evidence provenance and safety audit results, establishing a traceable evidence trail. The final auditable recommendation report is represented as
\begin{equation}
R_T=\left\langle R_T^{\mathrm{drug}},R_T^{\mathrm{set}},R_T^{\mathrm{note}}\right\rangle.
\end{equation}
The report contains drug-level evidence records, the joint audit of the complete medication set, and patient-specific medication considerations for subsequent clinical review.

\section{Experiments}

\subsection{Experimental Setup}

\textbf{Data and Experimental Resources.} RxMAS is evaluated on MIMIC-III \citep{johnson2016mimiciii} and MIMIC-IV \citep{johnson2023mimiciv}. For each dataset, we assign two-thirds of patients to training and one-sixth each to validation and testing, with no patient overlap. Only pre-decision longitudinal EHRs serve as input, while target-visit medications are used as evaluation labels. The empirical evidence base and prescribing priors use training data only. Medications are mapped to DrugMAP DM IDs and ATC level 4 categories for drug-level and ATC-level evaluation, respectively \citep{li2025drugmap,blix2024classification}. DrugMAP, PrimeKG \citep{chandak2023primekg}, and DDInter \citep{xiong2022ddinter} support indication verification and safety auditing. RxMAS invokes LLMs via OpenAI-compatible APIs using the OpenAI Python SDK v2.29.0. Supervised baselines were reproduced on an NVIDIA RTX 5090 GPU.

\textbf{Baselines.} The supervised reference models are CARMEN \citep{chen2023carmen}, GAMENet \citep{shang2019gamenet}, LEAP \citep{zhang2017leap}, and VITA \citep{kim2024vita}. We also compare RxMAS with the medical LLM and agent baselines ChatDoctor \citep{li2023chatdoctor}, ClinicalGPT \citep{wang2023clinicalgpt}, and RareAgents \citep{chen2026rareagents}, and with directly prompted GPT-4o \citep{openai2024gpt4o}, Qwen3-Max \citep{yang2025qwen3}, and DeepSeek-V4 \citep{deepseekai2026v4}.

\textbf{Evaluation Protocol and Metrics.} We use validation sets for parameter analysis and test sets otherwise. Supervised baselines use the best validation checkpoint, while RxMAS parameters are selected on the validation set and fixed before testing. Each reported result is based on five runs. Macro-averaged Precision, Recall, F1, and Jaccard are reported at both drug and ATC level 4. DDI and R-DDI measure overall and severe RED-level interaction rates, respectively, while Drugs denotes the mean number of medications per target visit. Report quality is assessed using SPR for evidence support \citep{chung2026verifact} and Claim Recall for medication-rationale completeness \citep{chu2025tracsum}. Gemini 3.8 Flash \citep{googledeepmind2026gemini38flash} and Claude Sonnet 5 \citep{anthropic2026sonnet5} serve as LLM judges, scoring reports on a 10-point scale across efficacy, safety, feasibility, and personalization using a rubric adapted from \citet{sengupta2026disagreement}. Their scores are averaged to obtain clinical appropriateness.

\subsection{Main Results}

\textbf{Drug-Level Results.} Table~\ref{tab:drug_results} shows that RxMAS improves F1 and Jaccard over all three directly prompted backbones on both datasets. On MIMIC-III, absolute gains are 3.22\% to 4.96\% in F1 and 2.77\% to 4.37\% in Jaccard. On MIMIC-IV, gains are 3.17\% to 7.23\% and 2.92\% to 6.33\%, respectively. DDI decreases in most matched comparisons, suggesting better control of interaction risk. The DeepSeek-V4 variant performs best, with F1/Jaccard scores of 0.4884/0.3354 on MIMIC-III and 0.4664/0.3201 on MIMIC-IV.

\textbf{ATC Level 4 Results.} In Table~\ref{tab:atc4_results}, absolute F1 gains over direct prompting are 1.55\% to 2.41\% on MIMIC-III and 1.07\% to 2.39\% on MIMIC-IV. Jaccard gains are 1.41\% to 2.29\% and 0.70\% to 2.50\%, respectively. Against the strongest supervised baselines, the best RxMAS variant by F1 gains 1.32\%/1.07\% and 3.90\%/2.74\% in F1/Jaccard, respectively. Lower DDI for some supervised baselines may partly reflect lower Recall and smaller medication sets.
\par

\subsection{Report Quality Evaluation}

\begingroup
As shown in Table~\ref{tab:report_quality}, RxMAS reports achieve SPR above 75\% and Claim Recall above 85\% across all three backbones. Compared with the corresponding reports generated by direct prompting, RxMAS reports score 0.42 to 0.67 points higher on clinical appropriateness. These findings suggest that RxMAS reports can support clinical review by making the evidence behind medication recommendations explicit.
\par
\endgroup

\begin{center}
\begingroup
\setlength{\tabcolsep}{2pt}
\small
\begin{tabular}{@{}lcccc@{}}
\toprule
\textbf{Backbone} & \textbf{SPR} & \textbf{Claim Recall} & \textbf{RxMAS} & \textbf{Direct Prompt}\\
\midrule
GPT-4o & 75.58\% & 85.58\% & 7.53 & 7.11\\
Qwen3-Max & 77.51\% & 88.27\% & 8.52 & 7.85\\
DeepSeek-V4 & 85.84\% & 91.92\% & 8.48 & 7.94\\
\bottomrule
\end{tabular}
\endgroup
\captionof{table}{Medication Recommendation Report Quality.}
\label{tab:report_quality}
\end{center}

\begin{table*}[!t]
\centering
\begingroup
\setlength{\tabcolsep}{1mm}
\fontsize{9}{10}\selectfont
\begin{tabular*}{\textwidth}{@{\extracolsep{\fill}}lcccccccccccc}
\toprule
 & \multicolumn{6}{c}{\textbf{MIMIC-III}} & \multicolumn{6}{c}{\textbf{MIMIC-IV}}\\
\cmidrule(lr){2-7}\cmidrule(lr){8-13}
\textbf{Variant} & \textbf{Prec.} & \textbf{Rec.} & \textbf{F1} & \textbf{Jacc.} & \textbf{DDI} & \textbf{Drugs} & \textbf{Prec.} & \textbf{Rec.} & \textbf{F1} & \textbf{Jacc.} & \textbf{DDI} & \textbf{Drugs}\\
\midrule
\textbf{Full system} & \textbf{0.5150} & \textbf{0.5014} & \textbf{0.4884} & \textbf{0.3354} & \textbf{0.0881} & \textbf{13.73} & \textbf{0.4661} & \textbf{0.5062} & \textbf{0.4664} & \textbf{0.3201} & \textbf{0.0879} & \textbf{13.11}\\
w/o similar cases & 0.4979 & 0.4791 & 0.4670 & 0.3179 & 0.0952 & 13.49 & 0.4533 & 0.4958 & 0.4543 & 0.3102 & 0.0910 & 13.17\\
w/o safety audit & 0.4896 & 0.4898 & 0.4688 & 0.3185 & 0.0977 & 14.08 & 0.4363 & 0.5056 & 0.4496 & 0.3051 & 0.0924 & 13.94\\
w/o med.-set selection & 0.4951 & 0.4856 & 0.4691 & 0.3190 & 0.0989 & 13.80 & 0.4536 & 0.4997 & 0.4563 & 0.3113 & 0.0911 & 13.28\\
w/o prescribing prior & 0.4485 & 0.4816 & 0.4453 & 0.2981 & 0.0841 & 15.00 & 0.4068 & 0.5036 & 0.4322 & 0.2892 & 0.0800 & 14.83\\
w/o fixed base & 0.5182 & 0.2025 & 0.2786 & 0.1696 & 0.1146 & 5.14 & 0.4489 & 0.2176 & 0.2820 & 0.1721 & 0.0572 & 5.59\\
\bottomrule
\end{tabular*}
\endgroup
\caption{Drug-Level Ablation Results for RxMAS with DeepSeek-V4.}
\label{tab:ablation}
\end{table*}

\subsection{Ablation Study}

Table~\ref{tab:ablation} presents five drug-level ablation variants to examine the contribution of individual components. Removing similar-case retrieval causes absolute F1 drops of 2.14\% and 1.21\% on MIMIC-III and MIMIC-IV, respectively, indicating that empirical prescribing evidence helps recover relevant candidates. Removing the prescribing prior mainly lowers Precision, suggesting its role in filtering medications with insufficient empirical support. Disabling safety auditing or medication-set-level adjudication decreases F1 and increases DDI, supporting patient-specific auditing and joint assessment of medication-set risk.

Removing the continuation medication set substantially lowers Recall, highlighting its importance for treatment continuity and medication-set completeness. On MIMIC-IV, this variant's lower DDI may largely reflect far fewer recommended medications rather than improved risk control.
\par

\subsection{Parameter Analysis}

\begin{table}[!b]
\centering
\begingroup
\setlength{\tabcolsep}{2pt}
\small
\begin{tabular}{lcccc}
\toprule
\textbf{Objective setting} & \textbf{Weights} & \textbf{F1} & \textbf{DDI} & \textbf{R-DDI}\\
\midrule
Indication only & $(1.0,0.0,0.0)$ & 0.4410 & 0.1351 & 0.0136\\
Group safety only & $(0.0,1.0,0.0)$ & 0.3946 & 0.1018 & 0.0089\\
Cross-DDI only & $(0.0,0.0,1.0)$ & 0.4000 & 0.1007 & 0.0068\\
Balanced & $(0.3,0.2,0.5)$ & 0.4208 & 0.1147 & 0.0076\\
\bottomrule
\end{tabular}
\endgroup
\caption{Validation Results by Objective Weights.}
\label{tab:weights}
\end{table}

\textbf{Prescribing-Prior Threshold.} Figure~\ref{fig:threshold} supports using 0.4 on both datasets to balance validation Macro-F1 and R-DDI. Recommendations remained stable with roughly $\pm$10\% threshold variation, averaging 97.41\% Jaccard similarity to the default sets across both datasets.

\begin{center}\begin{minipage}{\columnwidth}\centering
\includegraphics[width=\columnwidth]{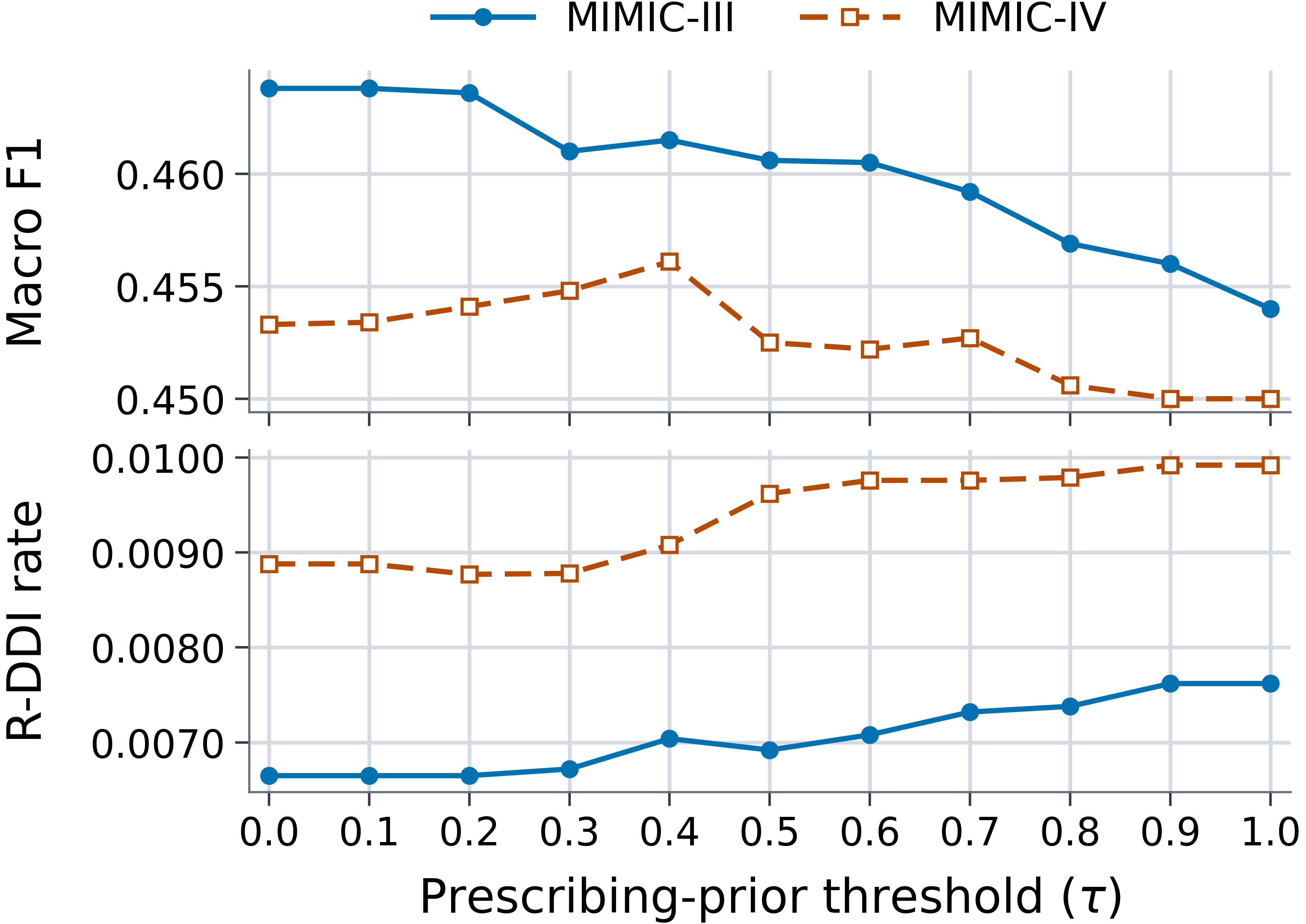}
\captionof{figure}{Effect of the Prescribing-Prior Threshold.}
\label{fig:threshold}
\end{minipage}\end{center}

\textbf{Multi-Objective Weights.} Table~\ref{tab:weights} shows that the weights $(0.3, 0.2, 0.5)$ reduce DDI and R-DDI with only a small decrease in F1. When the weights were perturbed by approximately $\pm$10\%, the mean Jaccard similarities between the perturbed and default medication sets were 99.20\% on MIMIC-III and 99.91\% on MIMIC-IV, indicating stable recommendations under weight changes.

\subsection{Case Study}

Figure~\ref{fig:case} presents a representative test case. GAMENet uses co-occurrence to predict medications without explaining individual drug choices. DeepSeek-V4 adds medications without documenting patient-specific safety checks. RxMAS documents the candidate source, indication evidence, and safety findings for each included or excluded drug.

\begin{center}
    \includegraphics[width=\columnwidth]{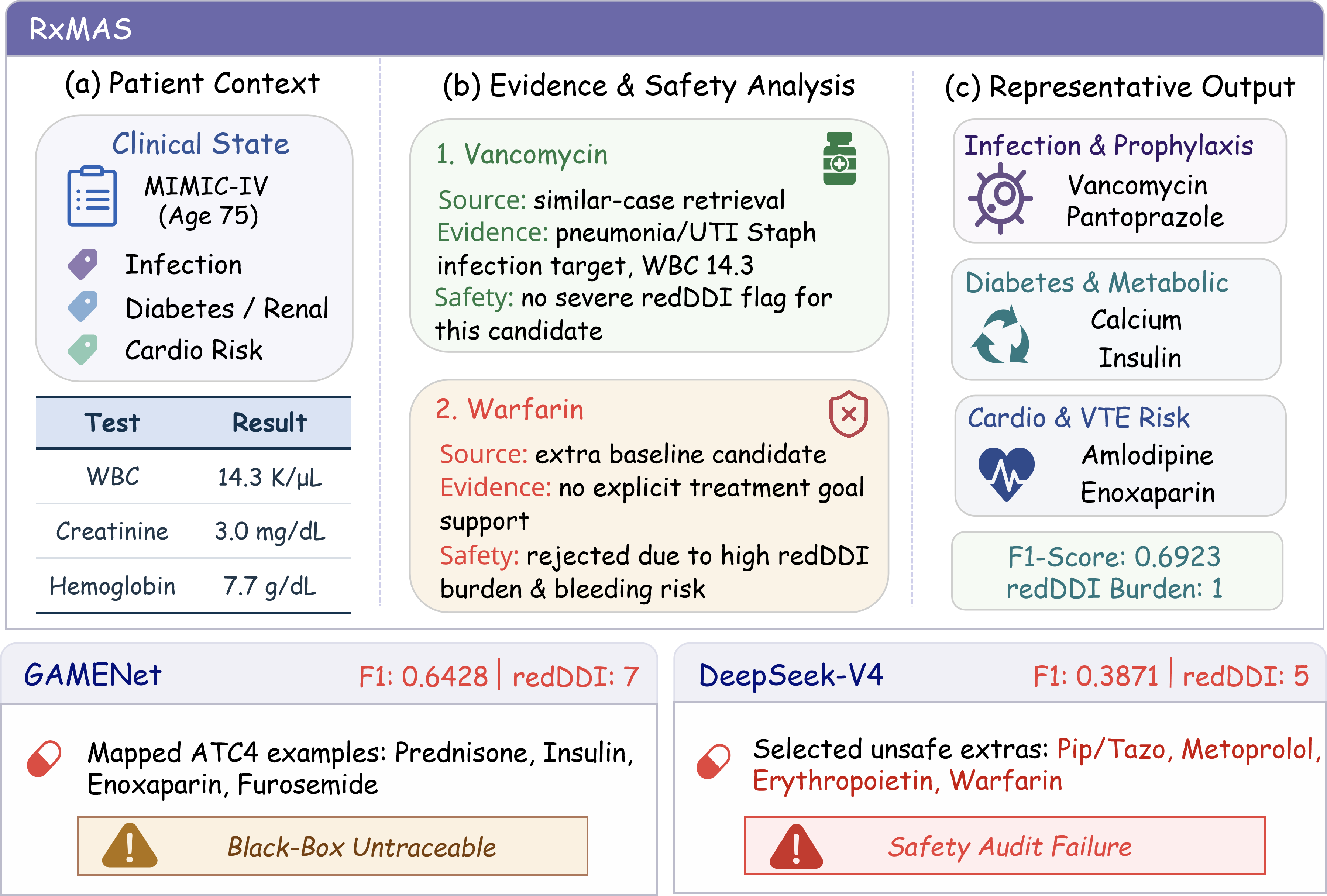}
    \captionof{figure}{Case Study of RxMAS and Baselines.}
    \label{fig:case}
\end{center}

\section{Conclusion}

We present RxMAS, an evidence-driven multi-agent system for traceable medication recommendation. RxMAS integrates dual-source evidence into medication-set adjudication within a hierarchical candidate space. Experiments on MIMIC-III and MIMIC-IV demonstrate improved recommendation performance, with lower DDI rates in most comparisons. RxMAS generates evidence-supported reports with higher clinical appropriateness scores. Future work will focus on external validation and clinician evaluation of evidence reliability and clinical appropriateness across settings.

\section*{Acknowledgments}
This work was supported by the National Natural Science Foundation of China (Grant No. 62606470) and the Fundamental Research Funds for the Provincial Universities of Zhejiang (Grant No. GK259909299001-006).

\begin{small}
\bibliography{RxMAS_AAAI_References}

\begin{thebibliography}{51}
\providecommand{\natexlab}[1]{#1}

\bibitem[{{Anthropic}(2026)}]{anthropic2026sonnet5}
{Anthropic}. 2026.
\newblock {Claude Sonnet 5} System Card.

\bibitem[{Asgari et~al.(2025)Asgari, Monta{\~n}a-Brown, Dubois, Khalil,
  Balloch, Au~Yeung, and Pimenta}]{asgari2025framework}
Asgari, E.; Monta{\~n}a-Brown, N.; Dubois, M.; Khalil, S.; Balloch, J.;
  Au~Yeung, J.; and Pimenta, D. 2025.
\newblock A Framework to Assess Clinical Safety and Hallucination Rates of LLMs
  for Medical Text Summarisation.
\newblock \emph{npj Digital Medicine}, 8: 274.

\bibitem[{Bhoi et~al.(2023)Bhoi, Lee, Hsu, and Tan}]{bhoi2023refine}
Bhoi, S.; Lee, M.~L.; Hsu, W.; and Tan, N.~C. 2023.
\newblock {REFINE}: A Fine-Grained Medication Recommendation System Using Deep
  Learning and Personalized Drug Interaction Modeling.
\newblock In \emph{Advances in Neural Information Processing Systems},
  volume~36, 24013--24024.

\bibitem[{Blix, McTaggart, and Vander~Stichele(2024)}]{blix2024classification}
Blix, H.~S.; McTaggart, S.; and Vander~Stichele, R. 2024.
\newblock Classification Systems in Drug Utilization.
\newblock In \emph{Drug Utilization Research}, 115--125. Wiley.

\bibitem[{Chandak, Huang, and Zitnik(2023)}]{chandak2023primekg}
Chandak, P.; Huang, K.; and Zitnik, M. 2023.
\newblock Building a Knowledge Graph to Enable Precision Medicine.
\newblock \emph{Scientific Data}, 10: 67.

\bibitem[{Chen et~al.(2026{\natexlab{a}})Chen, Li, Jia, Chen, Pang, Chen, Li,
  Wang, Bu, and Wu}]{chen2026beyond}
Chen, H.; Li, W.; Jia, J.; Chen, Y.; Pang, X.; Chen, Y.; Li, G.; Wang, H.; Bu,
  J.; and Wu, L. 2026{\natexlab{a}}.
\newblock Beyond the Individual: Virtualizing Multi-Disciplinary Reasoning for
  Clinical Intake via Collaborative Agents.
\newblock In \emph{Findings of the Association for Computational Linguistics:
  {ACL} 2026}, 16074--16101.

\bibitem[{Chen et~al.(2023)Chen, Li, Geng, and Wang}]{chen2023carmen}
Chen, Q.; Li, X.; Geng, K.; and Wang, M. 2023.
\newblock Context-Aware Safe Medication Recommendations with Molecular Graph
  and {DDI} Graph Embedding.
\newblock \emph{Proceedings of the AAAI Conference on Artificial Intelligence},
  37(6): 7053--7060.

\bibitem[{Chen et~al.(2026{\natexlab{b}})Chen, Jin, Mao, Wang, Zhang, and
  Chen}]{chen2026rareagents}
Chen, X.; Jin, Y.; Mao, X.; Wang, L.; Zhang, S.; and Chen, T.
  2026{\natexlab{b}}.
\newblock {RareAgents}: Autonomous Multi-Disciplinary Team for Rare Disease
  Diagnosis and Treatment.
\newblock \emph{Proceedings of the AAAI Conference on Artificial Intelligence},
  40(1): 101--109.

\bibitem[{Chen et~al.(2026{\natexlab{c}})Chen, Chen, Chen, Xu, Ding, Wu, Bu,
  and Li}]{chen2026uromas}
Chen, Y.; Chen, H.; Chen, Y.; Xu, J.; Ding, L.; Wu, L.; Bu, J.; and Li, G.
  2026{\natexlab{c}}.
\newblock {UroMAS}: A Multi-Agent System for Automated Patient Interview,
  Clinical Documentation, and Initial Management Planning in Urolithiasis.
\newblock \emph{European Urology}, 89.
\newblock {EAU} 2026 congress abstract {A0421}.

\bibitem[{Choi et~al.(2016)Choi, Bahadori, Sun, Kulas, Schuetz, and
  Stewart}]{choi2016retain}
Choi, E.; Bahadori, M.~T.; Sun, J.; Kulas, J.; Schuetz, A.; and Stewart, W.
  2016.
\newblock {RETAIN}: An Interpretable Predictive Model for Healthcare Using
  Reverse Time Attention Mechanism.
\newblock In \emph{Advances in Neural Information Processing Systems},
  volume~29, 3504--3512.

\bibitem[{Chu et~al.(2025)Chu, Li, Frihat, Gu, Lodde, Livingstone, and
  Fuhr}]{chu2025tracsum}
Chu, B.; Li, M.; Frihat, S.; Gu, C.; Lodde, G.; Livingstone, E.; and Fuhr, N.
  2025.
\newblock {TracSum}: A New Benchmark for Aspect-Based Summarization with
  Sentence-Level Traceability in Medical Domain.
\newblock In \emph{Proceedings of the 2025 Conference on Empirical Methods in
  Natural Language Processing}, 844--864.

\bibitem[{Chung et~al.(2026)Chung, Swaminathan, Goodell, Kim, Reincke, Han,
  Deverett, Sadeghi, Ariss, Ghanem, Seong, Lee, Coombes, Bradshaw, Sufian,
  Hong, Nguyen, Rasouli, Kamra, Burbridge, McAvoy, Saffary, Ma, Dash, Xie,
  Wang, Schmiesing, Shah, and Aghaeepour}]{chung2026verifact}
Chung, P.; Swaminathan, A.; Goodell, A.~J.; Kim, Y.; Reincke, S.~M.; Han, L.;
  Deverett, B.; Sadeghi, M.~A.; Ariss, A.-B.; Ghanem, M.; Seong, D.; Lee,
  A.~A.; Coombes, C.~E.; Bradshaw, B.; Sufian, M.~A.; Hong, H.~J.; Nguyen,
  T.~P.; Rasouli, M.~R.; Kamra, K.; Burbridge, M.~A.; McAvoy, J.~C.; Saffary,
  R.; Ma, S.~P.; Dash, D.; Xie, J.; Wang, E.~Y.; Schmiesing, C.~A.; Shah, N.;
  and Aghaeepour, N. 2026.
\newblock Verifying Facts in Patient Care Documents Generated by Large Language
  Models Using Electronic Health Records.
\newblock \emph{{NEJM AI}}, 3(1): AIdbp2500418.

\bibitem[{{DeepSeek-AI}(2026)}]{deepseekai2026v4}
{DeepSeek-AI}. 2026.
\newblock {DeepSeek-V4} Technical Report.
\newblock Technical report and model card.
\newblock Released April 24, 2026.

\bibitem[{Fan et~al.(2025)Fan, Gao, Shi, Gong, Zhao, and Feng}]{fan2025flame}
Fan, C.; Gao, C.; Shi, W.; Gong, Y.; Zhao, Z.; and Feng, F. 2025.
\newblock Fine-Grained List-Wise Alignment for Generative Medication
  Recommendation.
\newblock In \emph{Advances in Neural Information Processing Systems},
  volume~38, 2103--2114.

\bibitem[{{Google DeepMind}(2026)}]{googledeepmind2026gemini38flash}
{Google DeepMind}. 2026.
\newblock {Gemini 3.8 Flash} Model Card.

\bibitem[{Hager et~al.(2024)Hager, Jungmann, Holland, Bhagat, Hubrecht, Knauer,
  Vielhauer, Makowski, Braren, Kaissis, and Rueckert}]{hager2024evaluation}
Hager, P.; Jungmann, F.; Holland, R.; Bhagat, K.; Hubrecht, I.; Knauer, M.;
  Vielhauer, J.; Makowski, M.; Braren, R.; Kaissis, G.; and Rueckert, D. 2024.
\newblock Evaluation and Mitigation of the Limitations of Large Language Models
  in Clinical Decision-Making.
\newblock \emph{Nature Medicine}, 30: 2613--2622.

\bibitem[{Jia et~al.(2026)Jia, Chen, Sun, Song, Wang, Bu, and
  Wu}]{jia2026scimind}
Jia, J.; Chen, H.; Sun, R.; Song, Y.; Wang, H.; Bu, J.; and Wu, L. 2026.
\newblock {Sci-Mind}: Cognitively-Inspired Adversarial Debate for Autonomous
  Mathematical Modeling.
\newblock arXiv:2603.27584.

\bibitem[{Johnson et~al.(2023)Johnson, Bulgarelli, Shen, Gayles, Shammout,
  Horng, Pollard, Hao, Moody, Gow, Lehman, Celi, and Mark}]{johnson2023mimiciv}
Johnson, A. E.~W.; Bulgarelli, L.; Shen, L.; Gayles, A.; Shammout, A.; Horng,
  S.; Pollard, T.~J.; Hao, S.; Moody, B.; Gow, B.; Lehman, L.-W.~H.; Celi,
  L.~A.; and Mark, R.~G. 2023.
\newblock {MIMIC-IV}, a Freely Accessible Electronic Health Record Dataset.
\newblock \emph{Scientific Data}, 10: 1.

\bibitem[{Johnson et~al.(2016)Johnson, Pollard, Shen, Lehman, Feng, Ghassemi,
  Moody, Szolovits, Celi, and Mark}]{johnson2016mimiciii}
Johnson, A. E.~W.; Pollard, T.~J.; Shen, L.; Lehman, L.-W.~H.; Feng, M.;
  Ghassemi, M.; Moody, B.; Szolovits, P.; Celi, L.~A.; and Mark, R.~G. 2016.
\newblock {MIMIC-III}, a Freely Accessible Critical Care Database.
\newblock \emph{Scientific Data}, 3: 160035.

\bibitem[{Kim et~al.(2025)Kim, Heo, Kim, and Kim}]{kim2025hidr}
Kim, T.; Heo, J.; Kim, H.; and Kim, S.-W. 2025.
\newblock {HI-DR}: Exploiting Health Status-Aware Attention and an {EHR} Graph+
  for Effective Medication Recommendation.
\newblock \emph{Proceedings of the AAAI Conference on Artificial Intelligence},
  39(11): 11950--11958.

\bibitem[{Kim et~al.(2024)Kim, Heo, Kim, Shin, and Kim}]{kim2024vita}
Kim, T.; Heo, J.; Kim, H.; Shin, K.; and Kim, S.-W. 2024.
\newblock {VITA}: ``Carefully Chosen and Weighted Less'' Is Better in
  Medication Recommendation.
\newblock \emph{Proceedings of the AAAI Conference on Artificial Intelligence},
  38(8): 8600--8607.

\bibitem[{Le, Tran, and Venkatesh(2018)}]{le2018dmnc}
Le, H.; Tran, T.; and Venkatesh, S. 2018.
\newblock Dual Memory Neural Computer for Asynchronous Two-View Sequential
  Learning.
\newblock In \emph{Proceedings of the 24th ACM SIGKDD International Conference
  on Knowledge Discovery and Data Mining}, 1637--1645.

\bibitem[{Li et~al.(2025)Li, Mou, Li, Xu, Yin, Zhang, and Zhu}]{li2025drugmap}
Li, F.; Mou, M.; Li, X.; Xu, W.; Yin, J.; Zhang, Y.; and Zhu, F. 2025.
\newblock {DrugMAP} 2.0: Molecular Atlas and Pharma-Information of All Drugs.
\newblock \emph{Nucleic Acids Research}, 53(D1): D1372--D1382.

\bibitem[{Li et~al.(2023)Li, Li, Zhang, Dan, Jiang, and
  Zhang}]{li2023chatdoctor}
Li, Y.; Li, Z.; Zhang, K.; Dan, R.; Jiang, S.; and Zhang, Y. 2023.
\newblock {ChatDoctor}: A Medical Chat Model Fine-Tuned on a Large Language
  Model Meta-AI ({LLaMA}) Using Medical Domain Knowledge.
\newblock \emph{Cureus}, 15(6): e40895.

\bibitem[{Li et~al.(2026)Li, Zhang, Wang, Zhang, Si, Zhang, and
  Lu}]{li2026finemed}
Li, Y.; Zhang, Q.; Wang, S.; Zhang, W.; Si, J.; Zhang, H.; and Lu, W. 2026.
\newblock Medication Mapping and Diagnosis Enhancement for Fine-Grained
  Medication Recommendation.
\newblock \emph{Information Sciences}, 123930.
\newblock In press; available online 22 July 2026.

\bibitem[{Liu et~al.(2024)Liu, Li, Zhou, Yin, Yang, Tang, Luo, Zeng, Jiang,
  Gao, Nigam, Nag, Yin, Hua, Zhou, Rohanian, Thakur, Clifton, and
  Clifton}]{liu2024clinicbench}
Liu, F.; Li, Z.; Zhou, H.; Yin, Q.; Yang, J.; Tang, X.; Luo, C.; Zeng, M.;
  Jiang, H.; Gao, Y.; Nigam, P.; Nag, S.; Yin, B.; Hua, Y.; Zhou, X.; Rohanian,
  O.; Thakur, A.; Clifton, L.; and Clifton, D.~A. 2024.
\newblock Large Language Models Are Poor Clinical Decision-Makers: A
  Comprehensive Benchmark.
\newblock In \emph{Proceedings of the 2024 Conference on Empirical Methods in
  Natural Language Processing}, 13696--13710.

\bibitem[{Meng et~al.(2024)Meng, Li, Hou, Lu, and Zhang}]{meng2024mgrn}
Meng, F.; Li, X.; Hou, X.; Lu, M.; and Zhang, Y. 2024.
\newblock {MGRN}: Toward Robust Drug Recommendation via Multi-View Gating
  Retrieval Network.
\newblock \emph{Bioinformatics}, 40(10): btae572.

\bibitem[{Mi et~al.(2024)Mi, Zu, Wang, and He}]{mi2024acdnet}
Mi, J.; Zu, Y.; Wang, Z.; and He, J. 2024.
\newblock {ACDNet}: Attention-Guided Collaborative Decision Network for
  Effective Medication Recommendation.
\newblock \emph{Journal of Biomedical Informatics}, 149: 104570.

\bibitem[{{OpenAI}(2024)}]{openai2024gpt4o}
{OpenAI}. 2024.
\newblock {GPT-4o} System Card.
\newblock System card.

\bibitem[{Qiao et~al.(2026)Qiao, Lin, Fan, Chen, Tang, and
  Zhang}]{qiao2026katmed}
Qiao, Z.; Lin, S.; Fan, J.; Chen, J.; Tang, Z.; and Zhang, Z. 2026.
\newblock {KATMed}: A Knowledge-Augmented Transformer Model for
  Contraindication-Aware Medication Recommendation in Comorbidities.
\newblock \emph{Journal of Biomedical Informatics}, 175: 104991.

\bibitem[{Sengupta and Panda(2026)}]{sengupta2026disagreement}
Sengupta, D.; and Panda, S. 2026.
\newblock Disagreement Between Human and {AI} Evaluation of Treatment Plans.
\newblock \emph{Scientific Reports}, 16(1): 4798.

\bibitem[{Shang et~al.(2019)Shang, Xiao, Ma, Li, and Sun}]{shang2019gamenet}
Shang, J.; Xiao, C.; Ma, T.; Li, H.; and Sun, J. 2019.
\newblock {GAMENet}: Graph Augmented {MEmory} Networks for Recommending
  Medication Combination.
\newblock \emph{Proceedings of the AAAI Conference on Artificial Intelligence},
  33(1): 1126--1133.

\bibitem[{Shi et~al.(2026)Shi, Chen, Mao, Yang, Hu, Ding, and
  Yu}]{shi2026realm}
Shi, C.; Chen, M.; Mao, Y.; Yang, C.; Hu, X.; Ding, J.; and Yu, Z. 2026.
\newblock {REALM}: An {MLLM}-Agent Framework for Open World {3D} Reasoning
  Segmentation and Editing on Gaussian Splatting.
\newblock In \emph{Proceedings of the {IEEE}/{CVF} Conference on Computer
  Vision and Pattern Recognition ({CVPR})}, 16779--16788.

\bibitem[{Shi et~al.(2024)Shi, Xu, Zhuang, Yu, Zhang, Wu, Zhu, Ho, Yang, and
  Wang}]{shi2024ehragent}
Shi, W.; Xu, R.; Zhuang, Y.; Yu, Y.; Zhang, J.; Wu, H.; Zhu, Y.; Ho, J.~C.;
  Yang, C.; and Wang, M.~D. 2024.
\newblock {EHRAgent}: Code Empowers Large Language Models for Few-Shot Complex
  Tabular Reasoning on Electronic Health Records.
\newblock In \emph{Proceedings of the 2024 Conference on Empirical Methods in
  Natural Language Processing}, 22315--22339.

\bibitem[{Singhal et~al.(2023)Singhal, Azizi, Tu, Mahdavi, Wei, Chung, Scales,
  Tanwani, Cole-Lewis, Pfohl, Payne, Seneviratne, Gamble, Kelly, Babiker,
  Schärli, Chowdhery, Mansfield, Demner-Fushman, Agüera~y Arcas, Webster,
  Corrado, Matias, Chou, Gottweis, Tomašev, Liu, Rajkomar, Barral, Semturs,
  Karthikesalingam, and Natarajan}]{singhal2023clinicalknowledge}
Singhal, K.; Azizi, S.; Tu, T.; Mahdavi, S.~S.; Wei, J.; Chung, H.~W.; Scales,
  N.; Tanwani, A.; Cole-Lewis, H.; Pfohl, S.; Payne, P.; Seneviratne, M.;
  Gamble, P.; Kelly, C.; Babiker, A.; Schärli, N.; Chowdhery, A.; Mansfield,
  P.; Demner-Fushman, D.; Agüera~y Arcas, B.; Webster, D.; Corrado, G.~S.;
  Matias, Y.; Chou, K.; Gottweis, J.; Tomašev, N.; Liu, Y.; Rajkomar, A.;
  Barral, J.; Semturs, C.; Karthikesalingam, A.; and Natarajan, V. 2023.
\newblock Large Language Models Encode Clinical Knowledge.
\newblock \emph{Nature}, 620: 172--180.

\bibitem[{Singhal et~al.(2025)Singhal, Tu, Gottweis, Sayres, Wulczyn, Amin,
  Hou, Clark, Pfohl, Cole-Lewis, Neal, Rashid, Schaekermann, Wang, Dash, Chen,
  Shah, Lachgar, Mansfield, Prakash, Green, Dominowska, Ag{"u}era~y Arcas,
  Toma{\v{s}}ev, Liu, Wong, Semturs, Mahdavi, Barral, Webster, Corrado, Matias,
  Azizi, Karthikesalingam, and Natarajan}]{singhal2025expert}
Singhal, K.; Tu, T.; Gottweis, J.; Sayres, R.; Wulczyn, E.; Amin, M.; Hou, L.;
  Clark, K.; Pfohl, S.~R.; Cole-Lewis, H.; Neal, D.; Rashid, Q.~M.;
  Schaekermann, M.; Wang, A.; Dash, D.; Chen, J.~H.; Shah, N.~H.; Lachgar, S.;
  Mansfield, P.~A.; Prakash, S.; Green, B.; Dominowska, E.; Ag{"u}era~y Arcas,
  B.; Toma{\v{s}}ev, N.; Liu, Y.; Wong, R.; Semturs, C.; Mahdavi, S.~S.;
  Barral, J.~K.; Webster, D.~R.; Corrado, G.~S.; Matias, Y.; Azizi, S.;
  Karthikesalingam, A.; and Natarajan, V. 2025.
\newblock Toward Expert-Level Medical Question Answering with Large Language
  Models.
\newblock \emph{Nature Medicine}, 31: 943--950.

\bibitem[{Wang et~al.(2023)Wang, Yang, Du, Fan, and Li}]{wang2023clinicalgpt}
Wang, G.; Yang, G.; Du, Z.; Fan, L.; and Li, X. 2023.
\newblock {ClinicalGPT}: Large Language Models Finetuned with Diverse Medical
  Data and Comprehensive Evaluation.
\newblock \emph{arXiv preprint arXiv:2306.09968}.

\bibitem[{Wang et~al.(2025)Wang, Zhu, Zhao, Zheng, Sui, Wang, Tang, Wang,
  Harrison, Pan, Gao, and Ma}]{wang2025colacare}
Wang, Z.; Zhu, Y.; Zhao, H.; Zheng, X.; Sui, D.; Wang, T.; Tang, W.; Wang, Y.;
  Harrison, E.~M.; Pan, C.; Gao, J.; and Ma, L. 2025.
\newblock {ColaCare}: Enhancing Electronic Health Record Modeling through Large
  Language Model-Driven Multi-Agent Collaboration.
\newblock In \emph{Proceedings of the ACM on Web Conference 2025}, 2250--2261.

\bibitem[{Wu, Wu, and Jing(2025)}]{wu2025armr}
Wu, F.; Wu, T.; and Jing, S. 2025.
\newblock {ARMR}: Adaptively Responsive Network for Medication Recommendation.
\newblock In \emph{Proceedings of the Thirty-Fourth International Joint
  Conference on Artificial Intelligence}, 7831--7839.

\bibitem[{Wu et~al.(2022)Wu, Qiu, Jiang, Qi, and Wu}]{wu2022cognet}
Wu, R.; Qiu, Z.; Jiang, J.; Qi, G.; and Wu, X. 2022.
\newblock Conditional Generation Net for Medication Recommendation.
\newblock In \emph{Proceedings of the ACM Web Conference 2022}, 935--945.

\bibitem[{Xiong et~al.(2022)Xiong, Yang, Yi, Wang, Wang, Zhu, Wu, Lu, Chen,
  Liu, Hou, and Cao}]{xiong2022ddinter}
Xiong, G.; Yang, Z.; Yi, J.; Wang, N.; Wang, L.; Zhu, H.; Wu, C.; Lu, A.; Chen,
  X.; Liu, S.; Hou, T.; and Cao, D. 2022.
\newblock {DDInter}: An Online Drug--Drug Interaction Database towards
  Improving Clinical Decision-Making and Patient Safety.
\newblock \emph{Nucleic Acids Research}, 50(D1): D1200--D1207.

\bibitem[{Xu and Li(2025)}]{xu2025kellm}
Xu, T.; and Li, B. 2025.
\newblock {KELLM}: Knowledge-Enhanced Label-Wise Large Language Model for Safe
  and Interpretable Drug Recommendation.
\newblock \emph{Electronics}, 14(1): 154.

\bibitem[{Yang et~al.(2025{\natexlab{a}})Yang, Li, Yang et~al.}]{yang2025qwen3}
Yang, A.; Li, A.; Yang, B.; et~al. 2025{\natexlab{a}}.
\newblock Qwen3 Technical Report.
\newblock \emph{arXiv preprint arXiv:2505.09388}.

\bibitem[{Yang et~al.(2021{\natexlab{a}})Yang, Xiao, Glass, and
  Sun}]{yang2021amicron}
Yang, C.; Xiao, C.; Glass, L.; and Sun, J. 2021{\natexlab{a}}.
\newblock Change Matters: Medication Change Prediction with Recurrent Residual
  Networks.
\newblock In \emph{Proceedings of the Thirtieth International Joint Conference
  on Artificial Intelligence}, 3728--3734.

\bibitem[{Yang et~al.(2021{\natexlab{b}})Yang, Xiao, Ma, Glass, and
  Sun}]{yang2021bsafedrug}
Yang, C.; Xiao, C.; Ma, F.; Glass, L.; and Sun, J. 2021{\natexlab{b}}.
\newblock {SafeDrug}: Dual Molecular Graph Encoders for Recommending Effective
  and Safe Drug Combinations.
\newblock In \emph{Proceedings of the Thirtieth International Joint Conference
  on Artificial Intelligence}, 3735--3741.

\bibitem[{Yang et~al.(2025{\natexlab{b}})Yang, Liu, Zhang, Cai, Che, and
  Xing}]{yang2025sdrbt}
Yang, H.; Liu, Y.; Zhang, L.; Cai, H.; Che, K.; and Xing, L.
  2025{\natexlab{b}}.
\newblock Patient Deep Spatio-Temporal Encoding and Medication Substructure
  Mapping for Safe Medication Recommendation.
\newblock \emph{Journal of Biomedical Informatics}, 163: 104785.

\bibitem[{Zhan et~al.(2026)Zhan, Wu, Lin, Bao, Wang, Cheng, Chen, Qin, and
  Zhu}]{zhan2026medcollab}
Zhan, Y.; Wu, X.; Lin, T.; Bao, Y.; Wang, X.; Cheng, W.; Chen, H.; Qin, F.; and
  Zhu, Z. 2026.
\newblock {MedCollab}: {IBIS}-Guided Multi-Agent Collaboration with
  Hierarchical Disease Relation Chains for Clinical Diagnosis.
\newblock In \emph{Natural Language Processing and Chinese Computing
  ({NLPCC})}.
\newblock Accepted. Preprint: arXiv:2603.01131.

\bibitem[{Zhang et~al.(2025)Zhang, Wen, Li, Song, Zhang, and
  Ma}]{zhang2025sspnet}
Zhang, H.; Wen, J.; Li, J.; Song, Y.; Zhang, L.-J.; and Ma, L. 2025.
\newblock {SSPNet}: Leveraging Robust Medication Recommendation with History
  and Knowledge.
\newblock In \emph{Proceedings of the Thirty-Fourth International Joint
  Conference on Artificial Intelligence}, 9465--9473.

\bibitem[{Zhang et~al.(2017)Zhang, Chen, Tang, Stewart, and
  Sun}]{zhang2017leap}
Zhang, Y.; Chen, R.; Tang, J.; Stewart, W.~F.; and Sun, J. 2017.
\newblock {LEAP}: Learning to Prescribe Effective and Safe Treatment
  Combinations for Multimorbidity.
\newblock In \emph{Proceedings of the 23rd ACM SIGKDD International Conference
  on Knowledge Discovery and Data Mining}, 1315--1324.

\bibitem[{Zhang et~al.(2026)Zhang, Liu, Guo, Sun, and Wu}]{zhang2026kehgcn}
Zhang, Z.; Liu, H.; Guo, X.; Sun, T.; and Wu, Z. 2026.
\newblock Knowledge-Enhanced Explainable Hypergraph Convolution Network for
  Medication Recommendation.
\newblock \emph{Proceedings of the AAAI Conference on Artificial Intelligence},
  40(19): 16424--16432.

\bibitem[{Zhu et~al.(2026)Zhu, Chen, Yan, Zhang, Wu, Zhan, Cheng, Zhao, Gu,
  Chen, Qin, and Yu}]{zhu2026pathlens}
Zhu, Z.; Chen, H.; Yan, Z.; Zhang, D.; Wu, Y.; Zhan, Y.; Cheng, W.; Zhao, M.;
  Gu, W.; Chen, Y.; Qin, F.; and Yu, G. 2026.
\newblock {PathLens}: A Lightweight Multimodal Reasoner for In-Depth Pathology
  Insights.
\newblock \emph{Knowledge-Based Systems}, 348: 116261.

\end{thebibliography}
\end{small}

\appendix
\setcounter{secnumdepth}{2}
\setcounter{equation}{0}
\setcounter{dbltopnumber}{2}
\renewcommand{\dbltopfraction}{0.9}

\section{Dataset and Implementation}
\setcounter{table}{0}
\subsection{Dataset Construction and Split}
We designate each patient's last eligible hospitalization as the target visit
and use earlier eligible visits as history. Current medications come from the
prescriptions recorded at the most recent prior hospitalization. All test
patients have at least one prior visit. Reference labels consist of eligible
target-visit medication orders and are used only for evaluation. We exclude
procedure-related agents, nutritional products, other nontherapeutic drugs,
duplicate entries, and unmapped orders. Within each visit, we normalize drug names to DrugMAP identifiers, remove
duplicate medications, and map the resulting identifiers to their ATC
Level 4 categories.

For each dataset, we assign two-thirds of patients to training and one-sixth
each to validation and testing, with no patient overlap. The retrieval library,
indices, and prescribing priors use training data. In the paired cohorts, DrugMAP
identifier coverage was 100\% for RxMAS and ranged from 99.70\% to 100\%
for the direct-prompting baselines.

\subsection{Dataset Statistics}
Table~\ref{tab:dataset} summarizes cohort sizes, clinical features, and
medication counts for each dataset split.
% Table A1
\par\smallskip\noindent\begin{minipage}{\columnwidth}
\centering
\begingroup
\setlength{\tabcolsep}{1.5pt}
\small
\begin{tabular*}{\columnwidth}{@{\extracolsep{\fill}}lcccccc@{}}
\toprule
 & \multicolumn{3}{c}{\textbf{MIMIC-III}} & \multicolumn{3}{c}{\textbf{MIMIC-IV}} \\
\cmidrule(lr){2-4}\cmidrule(lr){5-7}
\textbf{Statistic} & \textbf{Train} & \textbf{Val.} & \textbf{Test} & \textbf{Train} & \textbf{Val.} & \textbf{Test} \\
\midrule
Patients & 3,259 & 815 & 815 & 4,668 & 1,166 & 1,166 \\
Historical visits & 5,395 & 1,428 & 1,300 & 12,394 & 2,997 & 3,091 \\
Unique medications & 201 & 192 & 189 & 254 & 224 & 223 \\
ATC Level 4 categories & 102 & 100 & 98 & 117 & 111 & 109 \\
\midrule
\multicolumn{7}{@{}l}{\emph{Per target visit}} \\
Diagnoses (mean) & 12.32 & 12.34 & 12.04 & 15.42 & 15.55 & 15.66 \\
Medications (mean) & 14.10 & 14.21 & 14.34 & 12.12 & 12.13 & 12.29 \\
Medications (median) & 13 & 13 & 14 & 11 & 12 & 12 \\
\bottomrule
\end{tabular*}
\endgroup
\captionof{table}{Dataset statistics by split.}
\label{tab:dataset}
\end{minipage}\par

\subsection{External Knowledge Resources}
RxMAS integrates DrugMAP, PrimeKG, and DDInter into its knowledge graph.
DrugMAP supplies entities and mechanistic relations for drugs, diseases,
targets, transporters, metabolic enzymes, and off-target effects. PrimeKG
adds indications, contraindications, and off-label uses. DDInter supplies
interactions and their severity levels. We standardize drug and disease
identifiers and link them to medications, diagnoses, and histories in
MIMIC for indication verification, knowledge retrieval, and patient-specific
safety auditing.

\subsection{Implementation Settings}
RxMAS invokes LLMs via OpenAI-compatible APIs using the OpenAI Python SDK
v2.29.0. Supervised baselines were reproduced on an NVIDIA RTX 5090 GPU.
The LLM backbones are GPT-4o, Qwen3-Max, and DeepSeek-V4.
MIMIC-III and MIMIC-IV are available through PhysioNet, subject to its
data access requirements and data-use agreements.
% Table A2
\begin{table}[!b]
\centering
\footnotesize
\begin{tabularx}{\linewidth}{@{}>{\raggedright\arraybackslash}p{.36\linewidth}Y@{}}
\toprule
\textbf{Parameter} & \textbf{Setting} \\
\midrule
Temperature & 0.1 \\
Maximum output tokens & Standard calls: 4,096. Clinical subtask planning: 8,192. \\
Patient history & Use all eligible prior visits. \\
Similar-case retrieval & Top \(K = 20\) \\
Similarity thresholds & High-confidence cases: 0.80. Supportive cases: 0.30. \\
Minimum prior support & Diagnosis--drug: 3. Drug--drug: 5. \\
Prescribing prior thresholds & Case-based candidates: 0.4. Supportive candidates: 0.1. \\
Indication support weights & Retrieval rank: 0.3. Medical knowledge evidence: 0.7. \\
Medical knowledge evidence weights & Direct: 1.0. Indirect: 0.5. Organ-specific: 0.05. \\
Objective weights & Therapeutic goal coverage: 0.3. Within-group safety: 0.2. Cross-group DDI safety: 0.5. \\
Safety coefficients & 0.40 / 0.10 / 0.20 \\
Repeated runs & 5 \\
\bottomrule
\end{tabularx}
\caption{Implementation settings for the final experiments.}
\label{tab:implementation}
\end{table}

% Table B1
\begin{table*}[!t]
\centering
\begingroup
\small
\begin{tabularx}{\linewidth}{@{}>{\raggedright\arraybackslash}p{.14\linewidth}YYY@{}}
\toprule
\textbf{Risk} & \textbf{RED trigger} & \textbf{YELLOW trigger} & \textbf{Decision effect} \\
\midrule
Drug--drug interactions & A direct DDI edge with Major severity. & A direct DDI edge with Moderate severity. & Where feasible, exclude new RED candidates. Retain alerts on current medications for review. \\\addlinespace
Drug--disease & A direct \field{CONTRAINDICATION} relation matches a baseline disease. & The protein on the mechanism path is associated with a baseline disease. The association is definitive or strong. & Exclude or apply a strong penalty to the implicated candidate. \\\addlinespace
Drug--vulnerable organ & An off-target protein is associated with a vulnerable organ and the action is \field{adr}, or an ADR term is present. & At least three distinct proteins are associated with a vulnerable organ and have qualifying PK/PD actions. & Penalize implicated candidates and add a monitoring prompt. Where feasible, exclude new RED candidates. \\
\bottomrule
\end{tabularx}
\endgroup
\caption{Safety alert triggers and their effects on medication decisions.}
\label{tab:alerts}
\tablenote{For a YELLOW organ-risk alert, at least three distinct proteins associated with a vulnerable organ must have qualifying actions. These actions are activity, binding, metabolism, transport, uptake, secretion, glucuronidation, sulfation, oxidation, reduction, and hydrolysis.}
\end{table*}
% Table B2
\begin{table*}[!t]
\centering
\begingroup
\setlength{\tabcolsep}{4pt}
\small
\begin{tabularx}{\textwidth}{@{}>{\raggedright\arraybackslash}p{0.10\textwidth}Y@{}}
\toprule
\textbf{Path} & \textbf{Knowledge graph path} \\
\midrule
\(\mathcal{P}_{\mathrm{DDI}}^{\mathrm{alert}}\) & \((d_i:\mathrm{DRUG})-[r:\mathrm{DDI}]-(d_j:\mathrm{DRUG})\) \\
\(\mathcal{P}_{\mathrm{DDI}}^{\mathrm{target}}\) & \((d_i)-[:\mathrm{TARGETS}]\rightarrow(p:\mathrm{PROTEIN})\leftarrow[:\mathrm{TARGETS}]-(d_j)\) \\
\(\mathcal{P}_{\mathrm{DDI}}^{\mathrm{PK}}\) & \((d_i)-[:\mathrm{PK}]\rightarrow(p:\mathrm{PROTEIN})\leftarrow[:\mathrm{PK}]-(d_j)\) \\
\(\mathcal{P}_{\mathrm{DIS}}^{\mathrm{direct}}\) & \((d:\mathrm{DRUG})-[r:\mathrm{CONTRAINDICATION}]\rightarrow(dis:\mathrm{DISEASE})\) \\
\(\mathcal{P}_{\mathrm{DIS}}^{\mathrm{mech}}\) & \((d:\mathrm{DRUG})-[:\mathrm{TARGETS}]\rightarrow(p:\mathrm{PROTEIN})\leftarrow[r:\mathrm{ASSOCIATED\_WITH}]-(dis:\mathrm{DISEASE})\) \\
\(\mathcal{P}_{\mathrm{ORG}}\) & \((d:\mathrm{DRUG})-[r_1:\mathrm{OFF\_TARGET}]\rightarrow(p:\mathrm{PROTEIN})-[r_2:\mathrm{EXPRESSED\_IN}]\rightarrow(o:\mathrm{ORGAN})\) \\
\addlinespace[0.2em]
\multicolumn{2}{@{}l@{}}{\(\mathrm{PK}\) denotes \(\mathrm{METABOLIZED\_BY}\) or \(\mathrm{TRANSPORTED\_BY}\).} \\
\bottomrule
\end{tabularx}
\endgroup
\caption{Knowledge graph retrieval paths used in safety auditing.}
\label{tab:paths}
\end{table*}

\subsection{Evaluation Protocol}
\paragraph{Statistical unit and cohorts.}
We evaluate one target visit per patient and report means and sample standard
deviations across patients where available. We use validation data for
parameter selection and test data for final evaluation.

\paragraph{Drug interaction rates.}
Let \(S_T\) be the recommended set at target visit \(T\), expressed as drug
identifiers or deduplicated ATC Level 4 categories. The rates are
\begin{align}
\mathrm{DDI}_T
  &= \frac{\sum_{i<j}\mathbb{1}_{\mathrm{DDI}}(s_i,s_j)}
  {|S_T|(|S_T|-1)/2},\label{eq:ddi}\\
\mathrm{R\text{-}DDI}_T
  &= \frac{\sum_{i<j}\mathbb{1}_{\mathrm{RED}}(s_i,s_j)}
  {|S_T|(|S_T|-1)/2}.\label{eq:rddi}
\end{align}
Both rates are zero when \(|S_T|<2\). For ATC Level 4 evaluation, we exclude
unmapped drugs and map drug-level interactions to the corresponding category
pairs.

\paragraph{Patient-specific risk rates.}
Let \(E_T^k\) be the evaluable drug--disease or drug--vulnerable-organ pairs at
target visit \(T\), with \(k\in\{\mathrm{dis},\mathrm{org}\}\). The RED risk
rate is
\begin{equation}
R_T^k = \frac{\sum_{(m,e)\in E_T^k}\mathbb{1}_{\mathrm{RED}}(m,e)}
{|E_T^k|}.\label{eq:risk}
\end{equation}
We determine alerts using the rules in Table~\ref{tab:alerts} and macro-average
the risk rates across target visits.

\paragraph{Risks involving newly added medications.}
For Table~\ref{tab:new-safety}, we use the most recent prior prescription as
the common reference. Drugs absent from it are newly added, identified by
DrugMAP ID in each target prescription or recommendation. DDI uses all
unordered pairs containing at least one new drug. For drug--disease and
drug--organ risks, we restrict \(E_T^k\) to pairs whose drug is newly added
and compute the fraction that trigger a RED alert.

\paragraph{Report quality.}
We freeze source-linked therapeutic targets, indications or candidate-use
relations, safety signals, and patient-risk matches before report generation.
We extract atomic factual propositions with sentence-level citations,
including uncited facts and factual premises in monitoring advice. Copied
fields, provenance boilerplate, and pure directives are excluded.
Across reports \(i\), SPR counts propositions fully supported by their
citations. Claim Recall counts frozen reference items covered in context.
\begin{align}
\mathrm{SPR} &=
  \frac{\sum_i N_i^{\mathrm{supported}}}{\sum_i N_i^{\mathrm{evaluable}}},
  \label{eq:spr}\\
\mathrm{Claim\ Recall} &=
  \frac{\sum_i N_i^{\mathrm{covered}}}{\sum_i N_i^{\mathrm{reference}}}.
  \label{eq:claim-recall}
\end{align}

% Queue the two distribution tables for the next page.
% Table C1
\begin{table*}[!t]
\centering
\begingroup
\setlength{\tabcolsep}{0.8mm}
\fontsize{8}{9.5}\selectfont
\resizebox{\textwidth}{!}{%
\begin{tabular}{lcccccccc}
\toprule
 & \multicolumn{4}{c}{\textbf{MIMIC-III}} & \multicolumn{4}{c}{\textbf{MIMIC-IV}} \\
\cmidrule(lr){2-5}\cmidrule(lr){6-9}
\textbf{Method} & \textbf{F1} & \textbf{Jacc.} & \textbf{DDI} & \textbf{R-DDI} & \textbf{F1} & \textbf{Jacc.} & \textbf{DDI} & \textbf{R-DDI} \\
\midrule
GPT-4o & 0.4128\(\pm\)0.1544 & 0.2708\(\pm\)0.1271 & 0.1062\(\pm\)0.0497 & 0.0118\(\pm\)0.0118 & 0.3894\(\pm\)0.1417 & 0.2523\(\pm\)0.1099 & 0.0926\(\pm\)0.0417 & 0.0105\(\pm\)0.0114 \\
Qwen3-Max & 0.4294\(\pm\)0.1539 & 0.2856\(\pm\)0.1262 & 0.1161\(\pm\)0.0682 & 0.0123\(\pm\)0.0216 & 0.4152\(\pm\)0.1522 & 0.2739\(\pm\)0.1257 & 0.0969\(\pm\)0.0606 & 0.0098\(\pm\)0.0166 \\
DeepSeek-V4 & 0.4438\(\pm\)0.1427 & 0.2963\(\pm\)0.1221 & 0.1253\(\pm\)0.0578 & 0.0139\(\pm\)0.0170 & 0.4347\(\pm\)0.1553 & 0.2909\(\pm\)0.1344 & 0.0990\(\pm\)0.0504 & 0.0100\(\pm\)0.0141 \\
ChatDoctor & 0.3234\(\pm\)0.1893 & 0.2087\(\pm\)0.1415 & 0.1056\(\pm\)0.1145 & 0.0138\(\pm\)0.0451 & 0.3196\(\pm\)0.2036 & 0.2090\(\pm\)0.1571 & 0.0714\(\pm\)0.1067 & 0.0074\(\pm\)0.0383 \\
ClinicalGPT & 0.1706\(\pm\)0.1137 & 0.0976\(\pm\)0.0700 & 0.1752\(\pm\)0.0911 & 0.0159\(\pm\)0.0201 & 0.1730\(\pm\)0.1094 & 0.0988\(\pm\)0.0680 & 0.1768\(\pm\)0.0860 & 0.0129\(\pm\)0.0187 \\
RareAgents & 0.2813\(\pm\)0.1308 & 0.1707\(\pm\)0.0930 & 0.0935\(\pm\)0.0721 & 0.0059\(\pm\)0.0137 & 0.2473\(\pm\)0.1337 & 0.1480\(\pm\)0.0911 & 0.0942\(\pm\)0.0732 & 0.0060\(\pm\)0.0135 \\
\midrule
\textbf{RxMAS (GPT-4o)} & 0.4624\(\pm\)0.1542 & 0.3145\(\pm\)0.1394 & 0.0955\(\pm\)0.0498 & 0.0071\(\pm\)0.0116 & 0.4617\(\pm\)0.1648 & 0.3156\(\pm\)0.1480 & 0.1001\(\pm\)0.0570 & 0.0091\(\pm\)0.0151 \\
\textbf{RxMAS (Qwen3-Max)} & 0.4616\(\pm\)0.1529 & 0.3133\(\pm\)0.1359 & 0.0950\(\pm\)0.0539 & 0.0067\(\pm\)0.0107 & 0.4523\(\pm\)0.1675 & 0.3077\(\pm\)0.1455 & 0.0922\(\pm\)0.0537 & 0.0089\(\pm\)0.0144 \\
\textbf{RxMAS (DeepSeek-V4)} & 0.4884\(\pm\)0.1445 & 0.3354\(\pm\)0.1304 & 0.0881\(\pm\)0.0478 & 0.0066\(\pm\)0.0105 & 0.4664\(\pm\)0.1670 & 0.3201\(\pm\)0.1485 & 0.0879\(\pm\)0.0499 & 0.0075\(\pm\)0.0129 \\
\bottomrule
\end{tabular}}
\endgroup
\caption{Drug-level performance and safety across target visits.}
\label{tab:drug-dist}
\end{table*}

% Table C2
\begin{table*}[!t]
\centering
\begingroup
\setlength{\tabcolsep}{0.8mm}
\fontsize{8}{9.5}\selectfont
\resizebox{\textwidth}{!}{%
\begin{tabular}{lcccccccc}
\toprule
 & \multicolumn{4}{c}{\textbf{MIMIC-III}} & \multicolumn{4}{c}{\textbf{MIMIC-IV}} \\
\cmidrule(lr){2-5}\cmidrule(lr){6-9}
\textbf{Method} & \textbf{F1} & \textbf{Jacc.} & \textbf{DDI} & \textbf{R-DDI} & \textbf{F1} & \textbf{Jacc.} & \textbf{DDI} & \textbf{R-DDI} \\
\midrule
\multicolumn{9}{l}{\emph{Supervised Baselines}} \\
CARMEN & 0.4100\(\pm\)0.1235 & 0.2654\(\pm\)0.0971 & 0.2862\(\pm\)0.0537 & 0.0402\(\pm\)0.0185 & 0.3043\(\pm\)0.1434 & 0.1880\(\pm\)0.1021 & 0.2156\(\pm\)0.0477 & 0.0222\(\pm\)0.0152 \\
GAMENet & 0.3945\(\pm\)0.2653 & 0.2787\(\pm\)0.2018 & 0.1871\(\pm\)0.1297 & 0.0331\(\pm\)0.0323 & 0.4785\(\pm\)0.1520 & 0.3277\(\pm\)0.1332 & 0.1861\(\pm\)0.0779 & 0.0241\(\pm\)0.0323 \\
LEAP & 0.4935\(\pm\)0.1407 & 0.3395\(\pm\)0.1290 & 0.2225\(\pm\)0.0717 & 0.0414\(\pm\)0.0301 & 0.4417\(\pm\)0.1470 & 0.2952\(\pm\)0.1253 & 0.1665\(\pm\)0.0637 & 0.0210\(\pm\)0.0275 \\
VITA & 0.5048\(\pm\)0.1381 & 0.3490\(\pm\)0.1244 & 0.2322\(\pm\)0.0799 & 0.0373\(\pm\)0.0352 & 0.4547\(\pm\)0.1860 & 0.3134\(\pm\)0.1614 & 0.1776\(\pm\)0.1165 & 0.0276\(\pm\)0.0472 \\
\midrule
\multicolumn{9}{l}{\emph{General LLMs}} \\
GPT-4o & 0.4926\(\pm\)0.1468 & 0.3379\(\pm\)0.1302 & 0.2052\(\pm\)0.0798 & 0.0316\(\pm\)0.0240 & 0.4733\(\pm\)0.1509 & 0.3223\(\pm\)0.1274 & 0.1781\(\pm\)0.0609 & 0.0228\(\pm\)0.0201 \\
Qwen3-Max & 0.4942\(\pm\)0.1489 & 0.3412\(\pm\)0.1337 & 0.2286\(\pm\)0.1059 & 0.0321\(\pm\)0.0322 & 0.4719\(\pm\)0.1575 & 0.3233\(\pm\)0.1436 & 0.2084\(\pm\)0.0969 & 0.0253\(\pm\)0.0309 \\
DeepSeek-V4 & 0.5025\(\pm\)0.1295 & 0.3456\(\pm\)0.1177 & 0.2348\(\pm\)0.0963 & 0.0353\(\pm\)0.0309 & 0.5017\(\pm\)0.1474 & 0.3481\(\pm\)0.1361 & 0.2028\(\pm\)0.0756 & 0.0288\(\pm\)0.0284 \\
\midrule
\multicolumn{9}{l}{\emph{Medical LLMs and Agents}} \\
ChatDoctor & 0.3554\(\pm\)0.1922 & 0.2331\(\pm\)0.1478 & 0.1901\(\pm\)0.1580 & 0.0314\(\pm\)0.0447 & 0.3528\(\pm\)0.2095 & 0.2350\(\pm\)0.1666 & 0.1489\(\pm\)0.1502 & 0.0208\(\pm\)0.0422 \\
ClinicalGPT & 0.2301\(\pm\)0.1273 & 0.1359\(\pm\)0.0828 & 0.1690\(\pm\)0.0929 & 0.0164\(\pm\)0.0237 & 0.2394\(\pm\)0.1305 & 0.1424\(\pm\)0.0871 & 0.1960\(\pm\)0.0915 & 0.0265\(\pm\)0.0361 \\
RareAgents & 0.3642\(\pm\)0.1408 & 0.2320\(\pm\)0.1098 & 0.1722\(\pm\)0.1088 & 0.0200\(\pm\)0.0335 & 0.3341\(\pm\)0.1482 & 0.2103\(\pm\)0.1109 & 0.1722\(\pm\)0.1086 & 0.0218\(\pm\)0.0385 \\
\midrule
\multicolumn{9}{l}{\emph{RxMAS Variants}} \\
\textbf{RxMAS (GPT-4o)} & 0.5167\(\pm\)0.1407 & 0.3608\(\pm\)0.1333 & 0.1935\(\pm\)0.0736 & 0.0277\(\pm\)0.0251 & 0.4972\(\pm\)0.1639 & 0.3473\(\pm\)0.1547 & 0.1790\(\pm\)0.0724 & 0.0273\(\pm\)0.0283 \\
\textbf{RxMAS (Qwen3-Max)} & 0.5177\(\pm\)0.1388 & 0.3614\(\pm\)0.1313 & 0.1991\(\pm\)0.0858 & 0.0261\(\pm\)0.0247 & 0.4826\(\pm\)0.1673 & 0.3342\(\pm\)0.1494 & 0.1853\(\pm\)0.0752 & 0.0251\(\pm\)0.0285 \\
\textbf{RxMAS (DeepSeek-V4)} & 0.5180\(\pm\)0.1279 & 0.3597\(\pm\)0.1185 & 0.1896\(\pm\)0.0748 & 0.0281\(\pm\)0.0272 & 0.5175\(\pm\)0.1572 & 0.3551\(\pm\)0.1443 & 0.1753\(\pm\)0.0702 & 0.0258\(\pm\)0.0277 \\
\bottomrule
\end{tabular}}
\endgroup
\caption{ATC Level 4 performance and safety across target visits.}
\label{tab:atc-dist}
\end{table*}

\paragraph{Clinical appropriateness.}
In the paired pilot, Gemini 3.8 Flash and Claude Sonnet 5 independently
scored anonymized reports against patient records using a common rubric.
They saw no method identities, target prescriptions, or peer scores.
Each gave one score from 0 to 10 for the explanations, considering
efficacy, safety, feasibility, and fit to the patient's clinical context.

\section{Knowledge Retrieval and Safety Auditing}
RxMAS retrieves interaction, contraindication, and organ-risk evidence using
predefined knowledge graph paths. For disease and organ paths, the system
expands identifiers for patients' baseline diseases and vulnerable organs
through equivalent nodes, then matches them to disease or organ nodes along
each path. As a result, the assessed risk of the same medication can vary
with the patient's baseline diseases or the organs identified as vulnerable.

RxMAS distinguishes evidence used for alert assignment from evidence used for
mechanistic explanation. Shared-target and shared metabolism or transport
paths provide mechanistic context for drug interactions but do not
independently trigger DDI alerts. For drug--disease risks, direct
contraindications and mechanism-level associations provide different levels
of evidence. Organ-risk alerts also consider adverse-reaction evidence and
how many distinct proteins support the relevant PK/PD mechanisms.

Tables~\ref{tab:alerts} and~\ref{tab:paths} summarize the alert rules and their
corresponding retrieval paths. The alert level determines how the retrieved
evidence is used to exclude candidates, adjust safety scores, and guide
patient-specific monitoring.

\section{Supplementary Experiments}
\subsection{Distributional Statistics}
Tables~\ref{tab:drug-dist} and~\ref{tab:atc-dist} report the mean and sample
standard deviation of F1, Jaccard, DDI, and R-DDI across target visits at the
drug and ATC Level 4 levels, respectively.

We assess differences between RxMAS and the baselines using patient-level
paired bootstrap resampling with 5,000 replicates. All comparisons are
statistically significant, with 95\% confidence intervals excluding zero
and Holm-adjusted two-sided \(p\)-values below 0.05.

\subsection{ATC Level 4 Ablation Study}
All ablated variants have lower F1 and Jaccard than the full system, as
Table~\ref{tab:atc-ablation} reports. Removing safety auditing or medication-set
selection raises DDI on both datasets. Removing the fixed set of continued
medications lowers recall and reduces the number of recommended medications.

% Table C3
\begin{table*}[t]
\centering
\begingroup
\setlength{\tabcolsep}{1mm}
\small
\begin{tabular*}{\textwidth}{@{\extracolsep{\fill}}l*{12}{c}}
\toprule
 & \multicolumn{6}{c}{\textbf{MIMIC-III}} & \multicolumn{6}{c}{\textbf{MIMIC-IV}} \\
\cmidrule(lr){2-7}\cmidrule(lr){8-13}
\textbf{Variant} & \textbf{Prec.} & \textbf{Rec.} & \textbf{F1} & \textbf{Jacc.} & \textbf{DDI} & \textbf{Drugs} & \textbf{Prec.} & \textbf{Rec.} & \textbf{F1} & \textbf{Jacc.} & \textbf{DDI} & \textbf{Drugs} \\
\midrule
\textbf{Full system} & \textbf{0.5747} & \textbf{0.5088} & \textbf{0.5180} & \textbf{0.3597} & \textbf{0.1896} & \textbf{13.48} & \textbf{0.5121} & \textbf{0.5458} & \textbf{0.5175} & \textbf{0.3551} & \textbf{0.1753} & \textbf{12.86} \\
w/o similar cases & 0.5613 & 0.4885 & 0.4985 & 0.3428 & 0.2029 & 13.24 & 0.5008 & 0.5362 & 0.4963 & 0.3455 & 0.1815 & 12.93 \\
w/o safety audit & 0.5502 & 0.4990 & 0.5001 & 0.3435 & 0.2049 & 13.82 & 0.4838 & 0.5487 & 0.4931 & 0.3417 & 0.1887 & 13.69 \\
w/o med.-set selection & 0.5565 & 0.4990 & 0.5003 & 0.3437 & 0.2016 & 13.54 & 0.4999 & 0.5401 & 0.4978 & 0.3462 & 0.1820 & 13.04 \\
w/o prescribing prior & 0.5115 & 0.4932 & 0.4805 & 0.3259 & 0.1836 & 14.56 & 0.4519 & 0.5413 & 0.4725 & 0.3223 & 0.1685 & 14.40 \\
w/o fixed base & 0.6552 & 0.2351 & 0.3318 & 0.2064 & 0.2635 & 5.13 & 0.5434 & 0.2609 & 0.3373 & 0.2127 & 0.1960 & 5.43 \\
\bottomrule
\end{tabular*}
\endgroup
\caption{ATC Level 4 ablation results.}
\label{tab:atc-ablation}
\end{table*}

\subsection{Additional Baseline Comparisons}
\paragraph{Analysis by historical visits.}
The persistence baseline carries forward medications from the most recent
prior visit. As shown in Table~\ref{tab:persistence}, RxMAS (DeepSeek-V4)
improves overall F1 by 5.38 and 3.38 percentage points on MIMIC-III and
MIMIC-IV, respectively. Across historical visit groups, RxMAS consistently
improves F1 and Jaccard while reducing DDI, with F1 gains ranging from 2.06 to
4.59 percentage points. These improvements are observed even among patients
with limited historical records.

\paragraph{Safety of newly added medications.}
As shown in Table~\ref{tab:new-safety}, RxMAS achieves lower rates across all
three safety metrics than actual prescriptions and direct prompting on both
datasets. Compared with direct prompting, DDI decreases by 4.74 and 2.10
percentage points on MIMIC-III and MIMIC-IV, respectively. The concurrent
reductions in drug--disease and drug--organ risks suggest improved control of
patient-specific risks beyond drug interactions.

\paragraph{Single-agent baseline with the same resources.}
We compare RxMAS with a single DeepSeek-V4-Flash agent given the same case
retrieval, prescribing priors, and medical knowledge resources. As shown in
Table~\ref{tab:single-agent}, providing these resources to a single agent does
not consistently improve F1 over direct prompting. In contrast, RxMAS
outperforms the single-agent baseline in drug-level F1 by 4.03 and 3.55
percentage points on MIMIC-III and MIMIC-IV, respectively. The corresponding
ATC Level 4 improvements are 1.99 and 3.90 percentage points. RxMAS also
achieves higher Jaccard scores and lower DDI rates at both levels, suggesting
that its structured decision-making adds value beyond access to the same
external resources alone.

% Table C4
\begin{table}[!ht]
\centering
\small
\setlength{\tabcolsep}{2pt}
\begin{tabular*}{\linewidth}{@{\extracolsep{\fill}}llrrrrrr@{}}
\toprule
 &  & \multicolumn{3}{c}{\textbf{MIMIC-III}} & \multicolumn{3}{c}{\textbf{MIMIC-IV}} \\
\cmidrule(lr){3-5}\cmidrule(lr){6-8}
\shortstack[l]{\textbf{Prior}\\\textbf{visits}} & \textbf{Method} & \textbf{F1} & \textbf{Jacc.} & \textbf{DDI} & \textbf{F1} & \textbf{Jacc.} & \textbf{DDI} \\
\midrule
All & Persistence & 0.4346 & 0.2931 & 0.1089 & 0.4326 & 0.2943 & 0.0983 \\
 & RxMAS & 0.4884 & 0.3354 & 0.0881 & 0.4664 & 0.3201 & 0.0879 \\
\addlinespace[3pt]
1 & Persistence & 0.4166 & 0.2771 & 0.1111 & 0.4225 & 0.2854 & 0.0968 \\
 & RxMAS & 0.4625 & 0.3128 & 0.0866 & 0.4491 & 0.3048 & 0.0854 \\
\addlinespace[3pt]
2 & Persistence & 0.4547 & 0.3121 & 0.1054 & 0.4503 & 0.3073 & 0.1025 \\
 & RxMAS & 0.4867 & 0.3334 & 0.0825 & 0.4831 & 0.3348 & 0.0937 \\
\addlinespace[3pt]
\(\geq\)3 & Persistence & 0.5162 & 0.3628 & 0.1024 & 0.4388 & 0.3011 & 0.0981 \\
 & RxMAS & 0.5491 & 0.3919 & 0.0858 & 0.4594 & 0.3149 & 0.0870 \\
\bottomrule
\end{tabular*}
\caption{Drug-level results by prior visit count.}
\label{tab:persistence}
\end{table}

% Table C5
\begin{table}[!ht]
\centering
\small
\setlength{\tabcolsep}{2pt}
\begin{tabular*}{\linewidth}{@{\extracolsep{\fill}}>{\raggedright\arraybackslash}p{.215\linewidth}*{6}{r}@{}}
\toprule
 & \multicolumn{3}{c}{\textbf{MIMIC-III}} & \multicolumn{3}{c}{\textbf{MIMIC-IV}} \\
\cmidrule(lr){2-4}\cmidrule(lr){5-7}
\textbf{Method} & \textbf{DDI} & \shortstack[r]{\textbf{Drug--}\\\textbf{Disease}} & \shortstack[r]{\textbf{Drug--}\\\textbf{Organ}} & \textbf{DDI} & \shortstack[r]{\textbf{Drug--}\\\textbf{Disease}} & \shortstack[r]{\textbf{Drug--}\\\textbf{Organ}} \\
\midrule
Prescriptions & 10.33\% & 0.98\% & 11.28\% & 9.20\% & 2.65\% & 12.60\% \\
DeepSeek-V4 & 10.07\% & 0.51\% & 6.89\% & 8.60\% & 2.08\% & 7.46\% \\
RxMAS & 5.33\% & 0.23\% & 5.21\% & 6.50\% & 1.59\% & 6.80\% \\
\bottomrule
\end{tabular*}
\caption{Safety of newly added medications.}
\label{tab:new-safety}
\end{table}

% Table C6
\begin{table}[!ht]
\centering
\small
\setlength{\tabcolsep}{2pt}
\begin{tabular*}{\linewidth}{@{\extracolsep{\fill}}lrrrrrr@{}}
\toprule
 & \multicolumn{3}{c}{\textbf{MIMIC-III}} & \multicolumn{3}{c}{\textbf{MIMIC-IV}} \\
\cmidrule(lr){2-4}\cmidrule(lr){5-7}
\textbf{Method} & \textbf{F1} & \textbf{Jacc.} & \textbf{DDI} & \textbf{F1} & \textbf{Jacc.} & \textbf{DDI} \\
\midrule
\addlinespace[2pt]
\multicolumn{7}{@{}l}{\itshape Drug Level} \\
Direct Prompt & 0.4438 & 0.2963 & 0.1253 & 0.4347 & 0.2909 & 0.0990 \\
Single Agent & 0.4481 & 0.3019 & 0.1103 & 0.4309 & 0.2879 & 0.0963 \\
RxMAS & 0.4884 & 0.3354 & 0.0881 & 0.4664 & 0.3201 & 0.0879 \\
\midrule
\multicolumn{7}{@{}l}{\itshape ATC Level 4} \\
Direct Prompt & 0.5025 & 0.3456 & 0.2348 & 0.5017 & 0.3481 & 0.2028 \\
Single Agent & 0.4981 & 0.3441 & 0.2382 & 0.4785 & 0.3282 & 0.2179 \\
RxMAS & 0.5180 & 0.3597 & 0.1896 & 0.5175 & 0.3551 & 0.1753 \\
\bottomrule
\end{tabular*}
\caption{Same-resource single-agent comparison.}
\label{tab:single-agent}
\end{table}

\section{Prompt Templates}

We present the core instructions from five RxMAS prompts. Runtime inputs include patient records, similar cases, prescribing statistics, retrieved evidence, and patient-specific safety findings. The first four require structured JSON. The fifth generates an auditable medication report.
\begin{rxprompt}{Clinical Subtask Planning}
\textbf{Task.} As a clinical pharmacist assistant, review diagnoses, chief complaint, procedures, abnormal labs, comorbidities, medication history, and clinical changes over time. Identify four to eight distinct pharmacotherapy subtasks when supported by the record. Omit specific drug names.

\textbf{Coverage dimensions.} active\_\allowbreak{}acute\_\allowbreak{}problem covers acute or unstable disorders, severe symptoms, and significant laboratory abnormalities. chronic\_\allowbreak{}continuation\_\allowbreak{}need covers ongoing therapy for chronic conditions. inpatient\_\allowbreak{}complication\_\allowbreak{}support\_\allowbreak{}need covers treatment related to procedures, immobility, organ or metabolic instability, and prevention or other inpatient support. discharge\_\allowbreak{}or\_\allowbreak{}longstay\_\allowbreak{}continuation\_\allowbreak{}need covers therapy with an ongoing indication during a long stay or at discharge.

\textbf{Subtask rules.} Use one subtask per treatment goal. Merge conditions only when they share a medication class. Require a documented indication for continuation. For inpatient support, use evidence from diagnoses, procedures, labs, notes, or the current regimen. Include an isolated lab abnormality only with an explicit diagnosis warranting treatment. Infer an underlying condition only when multiple findings strongly support it. Avoid duplicate subtasks.

\textbf{Priority.} Assign critical to life-threatening acute conditions, high to acute or unstable chronic conditions requiring immediate treatment, and medium to stable chronic disease, symptom control, prevention, or elective treatment.

\textbf{Output.} Return strict JSON with clinical\_\allowbreak{}subtasks and therapeutic\_\allowbreak{}bundles. Each subtask has subtask\_\allowbreak{}id, description, related\_\allowbreak{}disease\_\allowbreak{}ids, related\_\allowbreak{}symptom\_\allowbreak{}ids, related\_\allowbreak{}organ\_\allowbreak{}ids, medication\_\allowbreak{}class\_\allowbreak{}hints, medication\_\allowbreak{}class\_\allowbreak{}hint\_\allowbreak{}evidence, and priority. medication\_\allowbreak{}class\_\allowbreak{}hints carries hint\_\allowbreak{}category, focus, and evidence; medication\_\allowbreak{}class\_\allowbreak{}hint\_\allowbreak{}evidence is keyed by category\_\allowbreak{}id:focus. Each bundle has title, included\_\allowbreak{}subtask\_\allowbreak{}ids, and rationale.
\end{rxprompt}
\begin{rxprompt}{Medication Reconciliation}
You are a clinical pharmacist. Review every pre-admission medication and decide whether to continue it during the current hospitalization.

\textbf{Decision rules.} Use keep only when high-confidence evidence shows that the medication class directly addresses a current clinical problem or underlying chronic condition. Use remove only for forbidden medications, significant safety or organ-risk conflicts, clear duplication, or lack of a current/chronic indication. For long lists, generally retain no more than half; retain more only when each additional drug has an explicit, high-confidence indication. Assess drugs individually, resolve uncertain cases using the current admission, and use clinical pharmacology to match classes to diagnoses (e.g., loop diuretics for heart failure, statins for coronary disease or hyperlipidemia, ACE inhibitors or ARBs for heart failure, hypertension, or CKD, beta blockers for heart failure, hypertension, or arrhythmia, and insulin or metformin for diabetes).

\textbf{Completeness and rationale.} Return one decision for each supplied medication; introduce no new drugs. Give a specific removal reason or the retained drug's supporting diagnosis, chronic condition, procedure-related need, or explicit indication.

\textbf{Output.} Return strict JSON with current\_\allowbreak{}drug\_\allowbreak{}decisions. Each entry contains drug\_\allowbreak{}id, name, decision (keep or remove), and a rationale of at most 15 words.
\end{rxprompt}
\begin{rxprompt}{Similar-Case Candidate Retrieval}
You are a clinical pharmacist. Use similar cases, prescribing frequencies, and co-prescribed pairs to recommend routine inpatient medications for the target subtask. Prioritize patient-specific indications and safety.

\textbf{Inpatient context.} Treat frequency as strong evidence only when a drug fits acute, active chronic, continuation, or inpatient support needs. Judge whether each drug is appropriate to initiate or continue during the current admission. For chronic\_\allowbreak{}continuation\_\allowbreak{}need or discharge\_\allowbreak{}or\_\allowbreak{}longstay\_\allowbreak{}continuation\_\allowbreak{}need, continuation requires an ongoing indication supported by the diagnosis or history and a compatible safety profile.

\textbf{Candidate rules.} Return up to five groups with distinct treatment strategies, minimal overlap, and varied mechanisms or classes. Prioritize frequent drugs appropriate for the therapeutic needs and indications. Exclude forbidden, unavailable, and duplicate drugs; skip contraindicated drugs or choose suitable class alternatives. Use clinical knowledge alone if cases/statistics are unavailable. Use one or two drugs per group, or three only if combination therapy is essential.

\textbf{Naming and output.} Use only international nonproprietary names without salts, brands, dosage forms, or strengths. Return strict JSON with groups. Each group has group\_\allowbreak{}id, generic medication names, and a patient-specific rationale.
\end{rxprompt}

\begin{rxprompt}{Supportive Candidate Retrieval}
You are a clinical pharmacist. Given the clinical context and fixed supportive-treatment hints in category--focus format, recommend up to two small medication groups addressing the specified categories and approximate therapeutic focus.

\textbf{Interpretation of hints.} The category ID defines eligible drugs; the focus specifies therapeutic direction (e.g., regular\_\allowbreak{}insulin, aspirin, warfarin, clopidogrel, low\_\allowbreak{}molecular\_\allowbreak{}weight\_\allowbreak{}heparin, ppi, oral\_\allowbreak{}iron, atypical\_\allowbreak{}coverage, anaerobic\_\allowbreak{}coverage, beta\_\allowbreak{}lactam\_\allowbreak{}coverage, fungal\_\allowbreak{}coverage). Return an empty result for unsafe, contraindicated, already-covered, or clinically inappropriate hints.

\textbf{Candidate rules.} Return at most two groups, each with at most two drugs. Choose one drug per category, or one drug covering two categories. Consider organ function, age, allergies, and DDI. Prefer first-line options with favorable safety profiles and stronger patient-specific evidence; common co-prescribing may support adjunctive or continuation therapy. Exclude drugs already in the regimen, use international nonproprietary names, and omit broad primary treatments. Fill gaps in common inpatient ATC Level 4 categories justified by the planning module.

\textbf{Output.} Return strict JSON with groups. Each group contains its hint, generic medication names, and a rationale of at most five words.
\end{rxprompt}
\begin{rxprompt}{Auditable Report Generation}
Fill the fixed RxMAS report using the supplied structured records. Copy patient factors, medication names, RETAIN or SELECT decisions, therapeutic targets, candidate sources, alert levels, and risk types directly from the input.

\textbf{Generated fields.} For each recommended medication, write a one- or two-sentence explanation from the supplied empirical prescribing and medical knowledge evidence. For each alert, provide a one- or two-sentence safety interpretation from the supplied direct risk, PK/PD, drug--target--organ, and patient-specific evidence. Add one concise monitoring consideration based on the recorded alert level, risk type, mechanism, patient-specific evidence, and monitoring cues.

\textbf{Constraints.} Use only drugs, evidence, mechanisms, risks, diagnoses, and conclusions in the input. Include specific tests, thresholds, dose changes, or interventions only when supplied. If evidence supports only general review, provide a risk-specific review or monitoring consideration. Describe mechanisms or patient-specific associations only when supported. Preserve medication decisions, avoid repeated information, and omit comparisons with actual prescriptions. Fill missing fields with not available and return only the completed report.

\end{rxprompt}

\end{document}